\documentclass{article} 
\usepackage{iclr2027_conference,times}

\usepackage{amsmath,amsfonts,bm}

\def\eqref#1{equation~\ref{#1}}

\def\1{\mathbbm{1}}

\DeclareMathAlphabet{\mathsfit}{\encodingdefault}{\sfdefault}{m}{sl}
\SetMathAlphabet{\mathsfit}{bold}{\encodingdefault}{\sfdefault}{bx}{n}

\newcommand{\KL}{D_{\mathrm{KL}}}
\newcommand{\TV}{D_{\mathrm{TV}}}

\usepackage{hyperref}       
\usepackage{url}            
\usepackage{booktabs}       
\usepackage{amsfonts}       
\usepackage{nicefrac}       
\usepackage{microtype}      
\usepackage{xcolor}         
\usepackage{makecell}
\usepackage{microtype}
\usepackage{graphicx}
\usepackage{enumitem}
\usepackage{booktabs} 
\usepackage{multirow}
\usepackage{paracol}
\usepackage{colortbl}
\usepackage{tcolorbox}
\usepackage[ruled,vlined]{algorithm2e}
\usepackage{algorithmic}
\usepackage{amsmath}
\usepackage{amssymb}
\usepackage{mathtools}
\usepackage{amsthm}
\usepackage{subfigure}

\usepackage[capitalize]{cleveref}

\theoremstyle{plain}
\newtheorem{theorem}{Theorem}[section]
\newtheorem{proposition}[theorem]{Proposition}

\newtheorem{corollary}[theorem]{Corollary}
\theoremstyle{definition}

\newtheorem{remark}[theorem]{Remark}
\crefname{assumption}{Assumption}{Assumptions}
\Crefname{assumption}{Assumption}{Assumptions}
\def\alg{{GMOPD}}

\usepackage{wrapfig}
\usepackage{floatrow}
\usepackage{float}
\usepackage{float}
\newfloatcommand{capbtabbox}{table}[][\FBwidth]

\newif\ifcomments
\commentstrue

\ifcomments
\newcommand{\sheng}[1]{%
	{\color{blue}~[Sheng: #1]}%
}
\else
\newcommand{\sheng}[1]{}
\fi

\title{Multi-Teacher On-Policy Distillation via\\ Gated Meta-Learning}

\author{Xingyuan Hua\textsuperscript{\rm 1}, Sheng Yue\textsuperscript{\rm 2}\thanks{Correspondence to: \texttt{yuesh5@mail.sysu.edu.cn}},Ju Ren\textsuperscript{\rm 1}\\
	\textsuperscript{\rm 1}Department of Computer Science and Technology, Tsinghua University, \\
	\textsuperscript{2}School of Cyber Science and Technology, Sun Yat-sen University Shenzhen Campus, \\
	\textsuperscript{3}College of Computer Science, Northwest University,
}
\iclrfinalcopy 
\begin{document}
	
	\maketitle
	
	\begin{abstract}
		Multi-teacher on-policy distillation (MOPD) consolidates multiple domain-specialized teachers into a single deployable student through dense on-policy supervision. Yet, we find that current methods easily suffer from a teacher-strengthening paradox---stronger teachers can yield a worse merged student---due to increasingly specialized reasoning patterns and the resulting loss of student-teacher overlap across domains. In this paper, we introduce \alg{}, a gated meta-learning framework for MOPD that optimizes teacher integration based on post-adaptation performance. We formulate each base-referenced OPD task as a KL-regularized RL problem and optimize a meta-objective that learns a shared initialization capable of rapidly adapting to each teacher. We further train an adaptive rank gate that selectively activates teacher-relevant LoRA ranks while protecting capabilities required by the remaining teachers. Together, these components preserve student-teacher overlap and mitigate cross-teacher forgetting. We evaluate \alg{} on six challenging benchmarks spanning mathematical reasoning, coding, scientific reasoning, instruction following, tool use, and general reasoning. Across multiple model scales, \alg{} consistently outperforms existing merging and distillation methods, scales to 20 heterogeneous teachers, and composes complementary capabilities beyond those of individual teachers.
	\end{abstract}
	
	\section{Introduction}
	\label{sec:introduction}
	
	Recent advances in large language model post-training have established on-policy distillation (OPD) as an effective paradigm for capability transfer, where a student generates its own trajectories and receives token-level supervision from a teacher on the states it actually visits~\citep{jiang2025fedhpd,gao2026openmopd}. Unlike conventional distillation on a static teacher-generated corpus, this on-policy interaction reduces the training--inference mismatch and provides dense training guidance even when task rewards are sparse~\citep{park2019relational,fan2025fedmkt,yue2024ollie,yue2024leverage}. Consequently, OPD has shown broad potential in strong-to-weak compression, where the capability of a large teacher is transferred into a smaller deployable model, and in self-distillation or iterative self-evolution, where knowledge exposed by a stronger context, checkpoint, or specialized variant is internalized back into the model parameters~\citep{ouyang2022training,guo2025deepseek,kumar2025training,zhou2025memento,hua2026learning}.
	
	More recently, research has extended OPD towards multi-domain model merging, where multiple specialized policies are consolidated into a single generalist model~\citep{ye2024openfedllm,jiang2025fedhpd,fan2025fedmkt,gao2026openmopd}. In a typical \emph{multi-teacher on-policy distillation} (MOPD) framework, a collection of teachers is first trained independently with RL on different domains. The student then samples trajectories from a multi-domain prompt mixture, and each trajectory is routed to the corresponding frozen teacher for dense token-level supervision on student-generated prefixes. Such a specialize-then-merge paradigm avoids forcing heterogeneous rewards, environments, and rollout systems into one joint RL process. It enables parallel teacher development and domain-specific training recipes, isolates failures within individual domains, and ultimately produces one deployable model without retaining the teacher ensemble.
	
\begin{figure}[t]
		\centering
		\includegraphics[width=\linewidth]{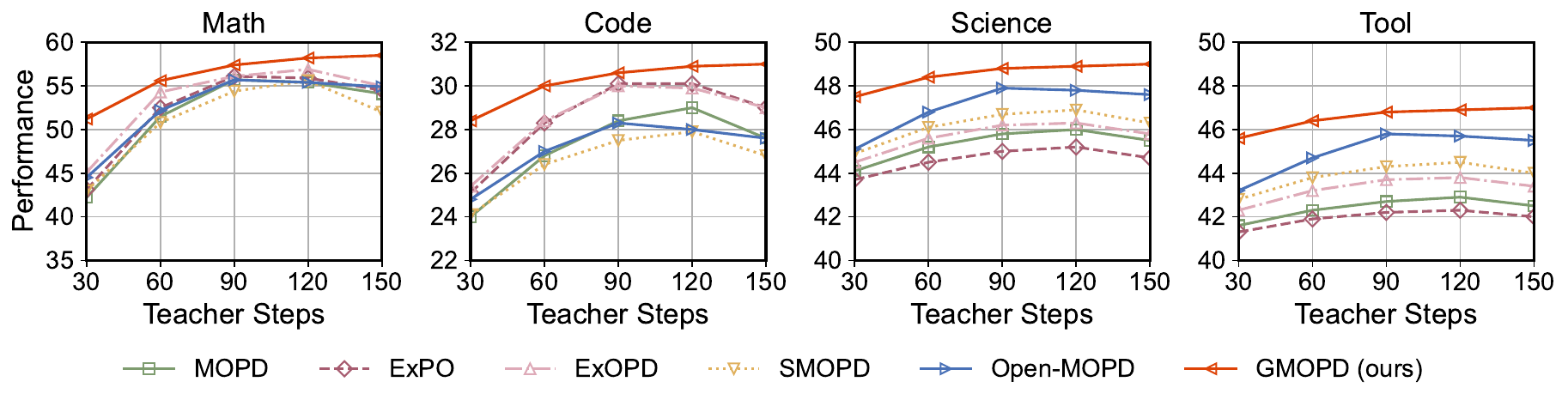}
		\caption{MOPD dynamics when checkpoints from different RL stages are used as controlled proxies for teacher capability. We independently train each domain teacher for different numbers of RL steps and perform MOPD from the same Qwen3-4B initialization. As teacher capability increases, conventional MOPD initially improves but eventually deteriorates because increasingly specialized teacher distributions amplify cross-domain interference, reducing student--teacher overlap and destabilizing reverse-KL updates.}
		\label{fig:motivation}
	\end{figure}

	Despite promising performance, we find that current MOPD methods typically suffer from a \textit{teacher strengthening paradox}, that is, stronger teachers do not necessarily yield a better merged student and can even lead to worse overall performance (as illustrated in \cref{fig:motivation}). We argue that this paradox arises because of the increasingly specialized reasoning patterns of stronger teachers. As a teacher improves in its own domain, RL can increasingly concentrate probability mass on successful trajectories, making its policy distribution more concentrated and its reasoning pattern more specialized~\citep{shao2024deepseekmath,guo2025deepseek,yu2025dapo}. Once the student is trained on one domain, its shared policy is pulled towards that reasoning pattern, altering the rollout distributions in other domains. These distributions may deviate substantially from those of the corresponding teachers and thus receive very low probability under that teacher. Since OPD evaluates reverse-KL supervision only on student-generated data, this mismatch can produce large but poorly directed updates, which can destabilize optimization and lead to policy collapse~\citep{jiang2025fedhpd,hua2026context,gao2026openmopd}.
	
	This paper therefore aims to answer the question: \emph{``How can a student learn from one specialized teacher without losing the on-policy overlap required to learn from the others?''} A natural approach is to freeze most of the shared student and confine each teacher-specific update to a lightweight low-rank subspace. However, standard LoRA cannot prevent a teacher-specific update from reducing the student's on-policy overlap with the remaining teachers, because all teachers still updates the same shared set of low-rank parameters~\citep{hu2022lora}. Directly lowering the LoRA rank reduces the number of adapted parameters, but simultaneously restricts the capacity needed to accommodate heterogeneous teacher knowledge~\citep{li2024matryoshka,zhang2024autolora}. This reveals a fundamental trade-off: teacher-specific updates must be sufficiently constrained to preserve cross-teacher overlap, while the student must retain enough capacity to accommodate heterogeneous teacher knowledge.
	
	To tackle this challenge, we introduce \underline{G}ated Meta \underline{M}ulti-Teacher \underline{O}n-\underline{P}olicy \underline{D}istillation (\alg{}), which integrates multiple specialized teachers into a shared student while mitigating cross-domain interference and preserving teacher-student distributional overlap throughout distillation. First, we introduce a meta-MOPD formulation that optimizes each teacher-specific update based on its resulting post-adaptation distillation performance, thereby enabling the student to learn a shared initialization that can rapidly adapt to every teacher. To efficiently acquire teacher-specific knowledge, we design a learnable rank gate that dynamically modulates the contribution of each LoRA rank, selectively adapting only the ranks relevant to each teacher while preserving those needed by the remaining teachers. Furthermore, we develop a two-term gate objective that jointly trains the meta-gate for rapid teacher adaptation and the shared low-rank matrices for multi-teacher knowledge preservation, yielding stable and scalable teacher integration with theoretical guarantees on teacher-student overlap and policy improvement.
	
	We systematically evaluate the proposed method across $6$ challenging domains, including mathematical reasoning, code reasoning, tool use, and general reasoning. The results demonstrate that \alg{} significantly improves the MOPD performance across all domains, consistently outperforming existing model-merging and distillation methods by $30\%$ to $50\%$ in terms of teacher recovery. Moreover, to the best of our knowledge, \alg{} is the first MOPD framework demonstrated to scale to as many as $20$ heterogeneous teachers, highlighting its scalability to large-scale multi-domain integration. \alg{} also maintains sufficient distributional overlap between the shared student and each domain teacher throughout optimization, continuously producing teacher-supported on-policy trajectories that provide reliable dense supervision for multi-teacher distillation.
	
	\section{Related Work}
	\label{sec:related_work}
	
	\textbf{Model Merging.} Model merging has recently attracted significant attention, as it enables multiple specialized checkpoints to be consolidated into one model without retaining an inference-time ensemble. One line of work focuses on direct parameter interpolation~\citep{matena2022merging,jin2022dataless,ortiz2023task,yang2024adamerging,yue2024momentum,yue2024federated,yue2024momentumton,wang2023air}. \citet{wortsman2022soups} average models fine-tuned from a common initialization by exploiting their tendency to remain in a shared low-loss region, while \citet{ilharco2023task} represents each specialization by its displacement from a shared base and composes behaviors through addition or subtraction of task vectors. Beyond direct composition, later methods explicitly reduce parameter interference. \citet{yadav2023ties} remove small updates, resolves sign disagreement, and merges only aligned coordinates, whereas \citet{yu2024dare} sparsify and rescales model deltas before merging. Albeit with promising results, these methods primarily define compatibility in parameter space, without explicitly considering the conditional behavior of the merged policy on the states it actually visits. Consequently, coordinate agreement may still produce destructive behavioral interference, while the induced policy shift and the performance of each individual domain remain uncontrolled.
	
	\textbf{On-Policy Distillation.} OPD refers to training a student on its own generated trajectories under token-level supervision from a teacher, and has recently attracted significant attention as it provides dense training signals for stable policy optimization~\citep{agarwal2024onpolicy,xu2024speculative,gu2024minillm,xiao2026mimo}. One line of work utilizes the in-context capability of the model for teacher construction, where a privileged view of the model acts as the teacher for an unprivileged version of itself~\citep{yang2024self,shenfeld2026self,qi2025context,hubotter2026reinforcement}. \citet{zhao2026self} introduce on-policy self-distillation with a verified solution available only to the teacher. \citet{zhang2026opsdl} distill stronger short-context behavior into a long-context policy, while \citet{li2026uopsd} construct privileged pseudo-solutions from self-consistent generations without external supervision. These methods convert capabilities accessible under a privileged context into persistent parametric knowledge. However, privileged self-distillation can degrade long reasoning traces~\citep{kaur2026rethinkingopsd}, and a higher teacher score does not necessarily provide compatible reasoning patterns or useful token-level guidance~\citep{li2026rethinkingopd}. More recently, research has extended OPD to model merging. \citep{ma2026mopd} separately train domain teachers with RL and route each student trajectory to its corresponding teacher. \citep{wang2026smopd} apply this specialize-then-merge paradigm to multi-reward RL. \citep{yang2026gopd} further extrapolate beyond imitation through a teacher--reference log-ratio. Albeit with promising results, these methods optimize teacher matching on student-generated trajectories without explicitly accounting for how adapting towards one specialized teacher alters the rollout distributions presented to the others. Consequently, the student may gradually lose on-policy overlap with non-primary teachers as teacher specialization increases, leaving cross-domain interference and the resulting optimization instability uncontrolled.
	
	\section{Preliminaries}
	\label{sec:preliminaries}
	
	\subsection{Agentic Tasks}
	Given the interactive and multi-turn nature of agentic tasks, we cast the tasks as an MDP, $\mathcal{M}\doteq\langle\mathcal{S},\mathcal{A},\mathcal{T},H,{r},\mu,\gamma\rangle$, consisting of state space $\mathcal{S}$, action space $\mathcal{A}$, dynamics function (environmental dynamics) $\mathcal{T}$, episode horizon $H$, reward function ${r}$, initial state distribution $\mu$, and discount factor $\gamma\in(0,1]$. $\mathcal{T}(s'|s,a)$ gives the probability of state $s'$ when taking action $a$ at state $s$. We represent an agentic policy model as $\pi_\theta(a|s)$, parameterized by $\theta\in\mathbb{R}^d$, which gives the probability of taking $a$ at $s$. At each discrete time step $t = 1, 2, \ldots, H$, the agent observes the current state $s_t \in \mathcal{S}$ and produces a textual action $a_t \in \mathcal{V}^n$, where $\mathcal{V}$ denotes the token vocabulary and $n$ is the maximum generation length. The environment then returns a scalar reward $r_t \in [0,R_\mathrm{max}]$ along with the next state $s_{t+1}$. An episode is thus represented as a trajectory:
	\begin{align}
		\tau = \{(s_1, a_1, r_1), \ldots, (s_H, a_H, r_H)\}.
	\end{align}
	Here, we utilize trajectory-level reward $R(\tau)\in\{0,1\}$, as rewards are sparse and terminal in practical agentic environments. Therefore, the learning objective is to maximize the expected trajectory reward:
	\begin{align}
		\max_\theta \mathcal{J}(\pi_\theta)\doteq \mathbb{E}_{\tau\sim \pi_\theta}[R(\tau)].
		\label{eq:objective}
	\end{align}
	
	\subsection{Multi-Teacher On-Policy Distillation}
	Multi-teacher on-policy distillation (MOPD) integrates the knowledge of multiple domain-specialized teachers into a single student, enabling broad cross-domain capabilities with lower deployment costs. Let $d\in\{1,\ldots,D\}$ index domains with prompt distribution $\mathcal{D}_d$, sampling probability $\rho$, and frozen teachers $\{\pi_d\}_{d=1}^{D}$. The student $\pi_\theta$ generates a response with $L$ tokens $y=(y_1,\ldots,y_L)$ for prompt $x$. Standard MOPD hard-routes domains and minimizes the on-policy reverse-KL objective~\citep{ma2026mopd} as follows:
	\begin{align}
		\min_\theta\mathcal{J}_{\mathrm{MOPD}}(\theta)
		=\mathbb{E}_{\substack{d\sim\rho,\,x\sim\mathcal{D}_d,y\sim\pi_\theta(\cdot| x)}}
		\left[\KL\big(\pi_\theta(\cdot|x)\|\pi_d(\cdot|x)\big)\right].
		\label{eq:mopd_objective}
	\end{align}
	Normally, MOPD distills different domains sequentially, where the student is trained on one domain at a time using supervision from its corresponding teacher. For domain $i$, the objective is to minimize the reverse KL:
	\begin{align}
		\min_\theta\mathcal{J}_{\rm OPD}(\theta)=\mathbb{E}_{\substack{x\sim\mathcal{D}_i,y\sim\pi_\theta(\cdot| x)}}\left[\KL\!\left(\pi_\theta(\cdot| x)\middle\|\pi_i(\cdot| x)\right)\right].
		\label{eq:domain_opd_reverse_kl}
	\end{align}
	We reformulate this objective by using the shared base model as the reference, i.e., $\pi_{\rm ref}\doteq\pi_0$~\citep{yang2026gopd} (see derivation in \cref{sec:reward}):
	\begin{align}
		\max_\theta\mathcal{J}_i(\theta)=\mathbb{E}_{\substack{x\sim\mathcal{D}_i,y\sim\pi_\theta(\cdot| x)}}\left[\log\frac{\pi_i(y| x)}{\pi_{\rm ref}(y| x)}-\KL(\pi_\theta(y| x)\|\pi_{\rm ref}(y| x))\right].
	\end{align}
	Therefore, the OPD objective is equivalent to a KL-regularized RL optimization with reward function:
	\begin{align}
		r_i(x,y)\doteq\log\frac{\pi_i(y| x)}{\pi_{\rm ref}(y| x)}.
		\label{eq:base_teacher_reward}
	\end{align}
	
	\section{Meta Multi-Teacher On-Policy Distillation}
	\label{sec:meta_mopd}
	
	To train a student capable of integrating multiple specialized teachers, we consider the setting of \emph{meta-MOPD}, where a meta-student is trained over multiple domain-specific distillation tasks so as to acquire common capabilities that enable rapid adaptation to each teacher. Specifically, given $D$ domains, we initialize all teachers from the same base model $\pi_0$ and independently optimize the $i$-th teacher on the domain prompt distribution $\mathcal{D}_i$ with its corresponding data. The resulting teacher $\pi_i$ is then frozen to provide token-level supervision for student trajectories sampled from $\mathcal{D}_i$, and each pair $(\mathcal{D}_i,\pi_i)$ defines one domain-specific distillation task.
	
	As the reverse-KL objective of OPD can be equivalently rewritten as a KL-regularized RL objective, each teacher-specific distillation task can be naturally viewed as an RL task with return $\mathcal{J}_i$. We thus formulate meta-MOPD as the following meta-RL problem:
	\begin{align}
		\min_{\theta}f(\theta)\doteq\sum_{i=1}^{D}\rho_i f_i\!\left(\theta-\eta\nabla f_i(\theta)\right),
		\label{eq:direct_meta_mopd_objective}
	\end{align}
	where $\eta>0$ is the inner stepsize, and $f_i$ denotes the objective of the $i$-th domain-specific distillation task, equivalently $f_i=-\mathcal{J}_i$ for the KL-regularized RL return $\mathcal{J}_i$. Given this formulation, we aim to learn a meta-student that not only preserves general reasoning capabilities, but can also acquire each teacher's domain-specific knowledge simultaneously.
	
	\begin{remark}
		\label{rem:meta_mopd}
		The strengths of \cref{eq:direct_meta_mopd_objective} are twofold. First, instead of independently minimizing the immediate distillation loss of each domain, meta-learning optimizes the student's post-adaptation performance across all teachers. It learns a shared initialization that maintains sufficient distributional overlap with every teacher and can rapidly acquire each teacher's specialized capabilities through only a few OPD steps, thereby mitigating excessively large reverse-KL signals, unstable policy updates, and cross-domain forgetting. Second, the meta objective preserves the student's ability to continue learning, rather than merely fitting the behaviors currently exhibited by the teachers. In conjunction with the base-referenced reward in \cref{eq:base_teacher_reward}, which exposes each teacher's domain-specific improvement relative to the shared reference policy, this retained learning ability enables the student to transfer and compose complementary improvements across teachers. Consequently, although beyond-teacher performance is not guaranteed by the distillation objective alone, the meta-student may generalize beyond the individual teachers and achieve stronger downstream performance on unseen evaluation prompts.
	\end{remark}
	
	We optimize \cref{eq:direct_meta_mopd_objective} using the ordinary one-step meta-gradient:
	\begin{align}
		\tilde\nabla f(\theta)=\sum_{i=1}^{D}\rho_i\left(I-\eta\tilde\nabla^2 f_i(\theta)\right)\tilde\nabla f_i(\theta_i^\prime),
		\label{eq:direct_meta_gradient}
	\end{align}
	where $I$ is the identity matrix, and $\theta'_i=\theta-\eta\tilde{\nabla} {f}_i(\theta;\tau)$. $\tilde{\nabla}{f}_i(\theta;\tau)$ and $\tilde{\nabla}^2{f}_i(\theta;\tau)$ denote estimators of policy gradient $\nabla {f}_i(\theta)$~\citep{williams1992simple} and policy Hessian $\nabla^2{f}_i(\theta)$~\citep{shen2019hessian}, respectively.
	
	\section{Gated Low-Rank Meta-MOPD}
	\label{sec:gated_lora}
	
	While the meta-MOPD objective provides a principled way to integrate multiple teachers into a single student, its direct implementation for large models remains non-trivial. This is because: (1) inner adaptation over full student parameters requires unrolling the OPD update and computing second-order derivatives through the entire model; and (2) updating the same parameters toward one teacher can shift the student's on-policy distribution away from the remaining teachers, thereby exacerbating cross-teacher interferene and cross-domain forgetting. To tackle these limitations, this section proposes a practical meta-MOPD algorithm based on adaptive rank gating, which selectively restricts teacher-specific adaptation to a low-dimensional parameter space.
	
	\subsection{Adaptive Rank Gate}
	\label{sec:gated_lora_parameterization}
	
	LoRA~\citep{hu2022lora} is an effective and commonly used parameter-efficient fine-tuning approach. It reparameterizes a weight matrix $\theta$ as $\theta=W_0+BA$, where $W_0$ is a frozen pretrained weight matrix, and $A\in\mathbb{R}^{r\times d}$ and $B\in\mathbb{R}^{d\times r}$ are low-rank matrices with rank $r\ll d$. This low-rank parameterization allows for incremental updates of the much smaller $A,B$ instead of the full weights.
	
	However, we find that a naive application of LoRA in our framework -- updating all low-rank matrices for each teacher -- leads to poor performance, as shown in \cref{tab:ablation}. The underlying rationale is that updating all low-rank matrices implicitly assumes the need to individually adapt all weights of $A,B$ for each teacher; however, even with low-rank parameterization, the number of trainable parameters remains substantial for an LLM student. It can result in over-adaptation to a teacher's specialized reasoning patterns rather than the common capabilities shared across teachers. Note that if we directly lower the rank to tackle this issue, it may reduce the expressiveness of learnable parameters and underfit heterogeneous teacher knowledge.
	
	To overcome this, we propose adaptive rank gating to selectively activate the most relevant ranks for each teacher instead of adapting all weights of the low-rank matrices. Specifically, for teacher $i$, we reparameterize its student model $\theta_i$ as follows:
	\begin{align}
		\theta_i=W_0+B\operatorname{diag}(\omega_i)A,
		\label{eq:gated_lora_parameterization}
	\end{align}
	where $A,B$ are shared low-rank matrices, and $\omega_i\in[0,1]^r$ is a soft gate vector controlling the contribution of each rank.
	
	Represent the meta-student as $\theta=W_0+B\operatorname{diag}(\omega)A$. We extend \cref{eq:direct_meta_mopd_objective} to the following objective:
	\begin{align}
		\min_{A,B,\omega} f(\omega;W_0,A,B)+f(A,B;W_0,\omega)\big|_{\eta=0},
		\label{eq:meta_gate_objective}
	\end{align}
	In \cref{eq:meta_gate_objective}, $f(\omega;W_0,A,B)$ represents the meta-MOPD objective from \cref{eq:direct_meta_mopd_objective}, used to find an optimal meta-gate $\omega^\star$ enabling the teacher-specific gate, $\omega_i=\omega^\star-\eta\nabla_\omega f_i(\omega^\star;\cdot)$, to quickly distill from each domain teacher. The second term, $f(A,B;W_0,\omega)|_{\eta=0}$, optimizes $A,B$ to perform well across all teachers (as $\eta=0$).
	
	\begin{remark}
		\label{rem:rank_gate_reasonable}
		The objective in \cref{eq:meta_gate_objective} explicitly decouples the learning processes of common and teacher-specific knowledge. The shared low-rank matrices $A,B$ capture the common, general-purpose knowledge across teachers, while teacher-specific distillation is controlled by a `tiny' gate vector $\omega_i$. This significantly reduces the number of teacher-specific parameters, thereby mitigating cross-teacher interference and lowering the computational burden by confining the Hessian calculation only to $\omega$.
	\end{remark}
	
	\subsection{Theoretical Analysis}
	\label{sec:theory}
	
	We next establish two consequences of the adaptive rank gate, with complete proofs deferred to \cref{sec:meta_gate_analysis}. Let $\theta^0=\theta(\omega;W_0,A,B)$ denotes the shared meta-student and $\theta^i=\theta(\omega_i;W_0,A,B)$ denotes the student after adapting only the gate to teacher $i$. For a complete response $y$, let $P_\theta(y| x)$ and $P_i(y| x)$ denote the trajectory distributions of the student and teacher $i$, respectively. We measure their overlap by:
	\begin{align}
		\operatorname{Ov}_i(\theta)
		\doteq
		\mathbb{E}_{x\sim\mathcal{D}_i}
		\left[
		\sum_y\min\{P_\theta(y| x),P_i(y| x)\}
		\right].
		\label{eq:main_overlap_definition}
	\end{align}
	For the learned parameters, define the observable per-teacher losses $\varepsilon_i^{\rm ad}\doteq f_i(\theta^i)$ and $\varepsilon_i^0\doteq f_i(\theta^0)$. The two terms of \cref{eq:meta_gate_objective} aggregate them as $F_{\rm ad}=\sum_i\rho_i\varepsilon_i^{\rm ad}$ and $F_0=\sum_i\rho_i\varepsilon_i^0$, where $\rho_i>0$ and $\sum_i\rho_i=1$. Because OPD satisfies $f_i(\theta)=\mathbb{E}_{x}\KL(P_\theta(\cdot| x)\|P_i(\cdot| x))$, the realized objective values directly certify trajectory overlap.
	
	\begin{proposition}[A posteriori gate-overlap certificate]
		\label{prop:main_teacher_overlap}
		For every teacher $i$, we have:
		\begin{align}
			\operatorname{Ov}_i(\theta^i)
			\ge 1-\sqrt{\frac{\varepsilon_i^{\rm ad}}{2}},
			\qquad
			\operatorname{Ov}_i(\theta^0)
			\ge 1-\sqrt{\frac{\varepsilon_i^0}{2}}.
			\label{eq:main_teacher_overlap_bound}
		\end{align}
		Moreover, the two gate-objective terms provide the weighted-average certificates:
		\begin{align}
			\sum_{i=1}^{D}\rho_i\operatorname{Ov}_i(\theta^i)
			\ge 1-\sqrt{\frac{F_{\rm ad}}{2}},
			\qquad
			\sum_{i=1}^{D}\rho_i\operatorname{Ov}_i(\theta^0)
			\ge 1-\sqrt{\frac{F_0}{2}}.
			\label{eq:main_average_overlap_bound}
		\end{align}
	\end{proposition}
	
	This certificate is evaluated from the losses attained after training and does not assume that taking a meta-gradient step automatically makes the objective smaller than a prescribed constant. The first term directly reduces the adapted losses $\varepsilon_i^{\rm ad}$, whereas the zero-step term reduces the shared losses $\varepsilon_i^0$. Thus, successful optimization tightens the corresponding empirical overlap bounds, while the teacher-specific gates provide specialized lookahead updates without overwriting $A,B$.
	
	We next relate the exact gate update $\omega_i=\omega-\eta\nabla_\omega f_i(\theta^0)$ to controlled OPD improvement. Let $\phi_i(\omega)=f_i(\theta(\omega;W_0,A,B))$ and $u_i=\nabla\phi_i(\omega)$. Assume that $\phi_i$ is $\beta_i$-smooth and that the policy is locally KL-smooth in the gate with constant $L_\omega$.
	
	\begin{proposition}[Gate-step OPD improvement and drift control]
		\label{prop:main_policy_improvement}
		Suppose the gate update remains in $[0,1]^r$. For any target per-token policy-KL radius $\delta>0$ and $u_i\ne0$, choose:
		\begin{align}
			0<\eta\le
			\min\left\{
			\frac{1}{\beta_i},
			\sqrt{\frac{2\delta}{L_\omega\|u_i\|_2^2}}
			\right\}.
			\label{eq:main_gate_stepsize}
		\end{align}
		Then the teacher-specific gate update satisfies:
		\begin{align}
			&\max_s\KL\!\left(
			\pi_{\theta^0}(\cdot| s)
			\middle\|
			\pi_{\theta^i}(\cdot| s)
			\right)
			\le\delta,
			\label{eq:main_gate_trust_region}\\
			&\mathcal{J}_i(\theta^i)-\mathcal{J}_i(\theta^0)
			\ge
			\eta\left(1-\frac{\beta_i\eta}{2}\right)\|u_i\|_2^2
			\ge\frac{\eta}{2}\|u_i\|_2^2\ge0.
			\label{eq:main_gate_return_improvement}
		\end{align}
		When $u_i=0$, the OPD-return improvement and the induced policy KL are both zero.
	\end{proposition}
	
	Combining the two propositions yields a cross-teacher retention certificate. For responses of at most $L$ tokens, any adapted teacher $i$, and any teacher $j$,
	\begin{align}
		\operatorname{Ov}_j(\theta^i)
		\ge
		1-\sqrt{\frac{\varepsilon_j^0}{2}}
		-\sqrt{\frac{L\delta}{2}}.
		\label{eq:main_cross_teacher_overlap}
	\end{align}
	Thus, the $r$-dimensional gate stepsize simultaneously controls rollout drift from the shared student and improves the teacher-specific OPD return. Importantly, the improvement statement concerns the KL-regularized OPD return induced by teacher $i$; the overlap bound, rather than an unsupported environmental-return claim, is what certifies retention with respect to the remaining teachers.
	
	\section{Experiment}
	\label{sec:experiments}
	
	In this section, we conduct experiments to evaluate the performance of \alg{} by answering the following questions:
	\begin{itemize}[leftmargin=*,nosep]
		\item How does \alg{} perform compared to existing RL, model-merging, and OPD methods across various domains?
		\item How does increasing teacher capability affect direct MOPD, and can \alg{} alleviate the teacher-strengthening paradox?
		\item How does \alg{} scale with the number of teachers?
		\item What are the effects of key parameters and components?
	\end{itemize}
	
	\subsection{Experiment Setup}
	\label{sec:experimental_setting}
	
	\paragraph{Environments.}
	We run experiments with 6 domains including 6 benchmarks: 1) \emph{Mathematical Reasoning}, including AIME25~\citep{maa_aime_2026}. 2) \emph{Code Reasoning}, including LiveCodeBench v6~\citep{jain2025livecodebench}. 3) \emph{Science Reasoning}, including GPQA-Diamond~\citep{rein2023gpqa}. 4) \emph{Instruction Following}, including IFBench~\citep{pyatkin2026generalizing}. 5) \emph{Tool Use}, including BFCL-v4~\citep{patil2025bfcl}. 6) \emph{General Reasoning}, including MMLU-Pro~\citep{wang2024mmlu}. Detailed descriptions of the environments and domain teachers can be found in \cref{sec:appendix_environments}.
	
	\paragraph{Baselines.} We evaluate our method against five strong baseline methods:
	\textbf{1)} \textbf{MOPD}~\citep{ma2026mopd} routes each student rollout to its corresponding domain teacher and minimizes the standard on-policy reverse KL. 
	\textbf{2)} \textbf{ExPO}~\citep{zheng2025expo} first averages the domain-teacher parameters and then extrapolates the resulting update direction away from the shared initialization. 
	\textbf{3)} \textbf{ExOPD}~\citep{yang2026gopd} generalizes OPD with reward extrapolation, scaling the teacher-induced reward beyond standard reverse-KL distillation. 
	\textbf{4)} \textbf{SMOPD}~\citep{wang2026smopd} first trains specialized teachers under different reward priorities and then merges their strengths through online policy distillation.
	\textbf{5)} \textbf{Open-MOPD}~\citep{gao2026openmopd} decouples gradient budget allocation from sequence length, and steers the optimization budget toward domains with the largest student–teacher gap.
	
	\paragraph{Reproducibility.} All details of our experiments are provided in \cref{sec:appendix_experiment_setup} in terms of the evaluation metric and hyperparameters, etc. We conduct experiments on Qwen3 with three model sizes (4B, 8B, and 30B-A3B), and disable thinking for both teacher construction and all distillation and evaluation rollouts. Model training employs VeRL~\citep{sheng2025hybridflow}; following the matched Qwen3-Non-Thinking OPD setting of \citet{yang2026gopd}, the sampling temperature is set to $1$ and the maximum generation length is $16{,}384$ tokens. All the experiments are run on Ubuntu 22.04.4 LTS with NVIDIA H800 GPUs.
	
	\subsection{Experiment Results}
	\label{sec:experiment_results}
	
	\paragraph{Comparative results.}
	\label{sec:comparative_results}
	
	To answer the first question, we compare \alg{} with all baselines across $6$ benchmarks and $3$ model scales. Selected results are presented in \cref{tab:main_results}, with full results reported in \cref{tab:main_results_4b,tab:main_results_8b,tab:main_results_30b,fig:curve}. We find that \alg{} consistently outperforms the baselines across all $6$ benchmarks, achieving higher average and worst-domain teacher recovery while maintaining balanced improvements across domains rather than improving one domain at the expense of others. On Qwen3-30B-A3B, \alg{} exceeds the strongest single-model baseline by $2.2$--$4.7$ points across the six domains and achieves $1.27$ average teacher recovery, demonstrating that it can not only preserve but also compose complementary teacher capabilities. Notably, \alg{} exhibits consistent merging gains across all three model scales, demonstrating that our approach can effectively scale with the underlying model capacity. \textrm{Mix-RL} directly optimizes the student using a mixture of domain rewards, but its sparse verifier signals cannot faithfully preserve the behaviors of individual teachers. \textrm{ExPO}~\citep{zheng2025expo} merges teachers through parameter extrapolation, but its static parameter operation cannot correct the distribution mismatch encountered during on-policy generation. \textrm{MOPD}~\citep{ma2026mopd} provides dense teacher supervision, but repeatedly updates the same student parameters toward different teachers, causing cross-domain interference as the student distribution moves away from previously learned teachers. \textrm{ExOPD}~\citep{yang2026gopd} amplifies the teacher-induced reward, which may further destabilize training when the teacher--student distribution gap is large, while \textrm{SMOPD}~\citep{wang2026smopd} lacks an explicit mechanism for isolating teacher-specific updates. Compared with these methods, \alg{} learns a shared meta-initialization that remains adaptable to every teacher and uses an adaptive rank gate to restrict each teacher-specific update to compatible low-rank capabilities, thereby maintaining teacher--student overlap and mitigating cross-domain forgetting throughout training.
	
	\begin{table}[t]
		\centering
		\caption{Performance (\%) on different datasets. The number of teachers is $6$ for all datasets. We highlight the best result.}
		\vspace{-0.5em}
		\label{tab:main_results}
		\resizebox{\linewidth}{!}{
			\begin{tabular}{lcccccccccc}
				\toprule
				Method & Single & Math & Code & Science & IF & Tool & General & Avg. $\operatorname{Rec}^{\mathrm T}$ & Worst $\operatorname{Rec}^{\mathrm T}$ & Avg. $\operatorname{Rec}^{\mathrm{OPD}}$ \\
				\midrule
				Initial student $\pi_0$ & \checkmark & $36.6$ & $39.0$ & $64.8$ & $49.9$ & $56.4$ & $79.1$ & $0.00$ & $0.00$ & $0.00$ \\
				RouteRL teachers & $\times$ & $69.0$ & $49.0$ & $72.5$ & $60.0$ & $63.5$ & $83.0$ & $1.00$ & $1.00$ & -- \\
				RouteOPD & $\times$ & $69.2$ & $49.2$ & $72.2$ & $59.7$ & $63.2$ & $82.8$ & $0.98$ & $0.95$ & $1.00$ \\
				\midrule
				Mix-RL & \checkmark & $61.9$ & $46.5$ & $69.4$ & $55.8$ & $60.7$ & $81.5$ & $0.66$ & $0.58$ & $0.67$ \\
				MOPD & \checkmark & $65.1$ & $48.2$ & $69.9$ & $55.0$ & $60.1$ & $81.4$ & $0.68$ & $0.50$ & $0.69$ \\
				ExPO & \checkmark & $65.8$ & $49.2$ & $69.0$ & $54.4$ & $59.7$ & $81.1$ & $0.65$ & $0.45$ & $0.66$ \\
				ExOPD & \checkmark & $69.6$ & $50.2$ & $70.5$ & $56.8$ & $61.4$ & $81.9$ & $0.83$ & $0.68$ & $0.85$ \\
				SMOPD & \checkmark & $67.1$ & $48.8$ & $71.1$ & $57.8$ & $62.1$ & $82.3$ & $0.86$ & $0.78$ & $0.88$ \\
				Open-MOPD & \checkmark & $68.8$ & $49.1$ & $72.0$ & $59.3$ & $62.9$ & $82.7$ & $0.95$ & $0.92$ & $0.90$ \\
				\textbf{\alg{} (ours)} & \checkmark & $\mathbf{72.0}$ & $\mathbf{52.5}$ & $\mathbf{74.5}$ & $\mathbf{62.5}$ & $\mathbf{65.5}$ & $\mathbf{84.5}$ & $\mathbf{1.27}$ & $\mathbf{1.09}$ & $\mathbf{1.30}$ \\
				\bottomrule
		\end{tabular}}
	\end{table}
	
	\paragraph{Effect of teacher capability.}
	\label{sec:teacher_strengthening}
	
	To answer the second question, we train each domain teacher for different numbers of RL steps and use the resulting checkpoints to construct teachers with varying capability levels. We present the full results in \cref{fig:motivation_full}. Since additional training steps do not necessarily yield a stronger teacher, we order these checkpoints according to their measured performance and perform MOPD from the same initial student under identical training budgets. As shown in \cref{fig:motivation}, the performance of standard MOPD initially improves as the teachers become stronger, but begins to decline once teacher capability exceeds a certain level. Meanwhile, its teacher-OPD recovery rate consistently decreases, indicating that the student retains a progressively smaller fraction of the knowledge that can be recovered through independent OPD. This result suggests that stronger domain teachers become increasingly specialized, causing updates toward different teachers to interfere with each other when their knowledge is integrated into a shared student. In contrast, \alg{} continues to benefit from stronger teachers and maintains substantially higher teacher-OPD recovery by learning a meta-initialization with sufficient teacher overlap and isolating teacher-specific updates through the adaptive rank gate.
	
	\begin{figure}[t]
		\centering
		\vspace{-1em}
		\includegraphics[width=0.95\linewidth]{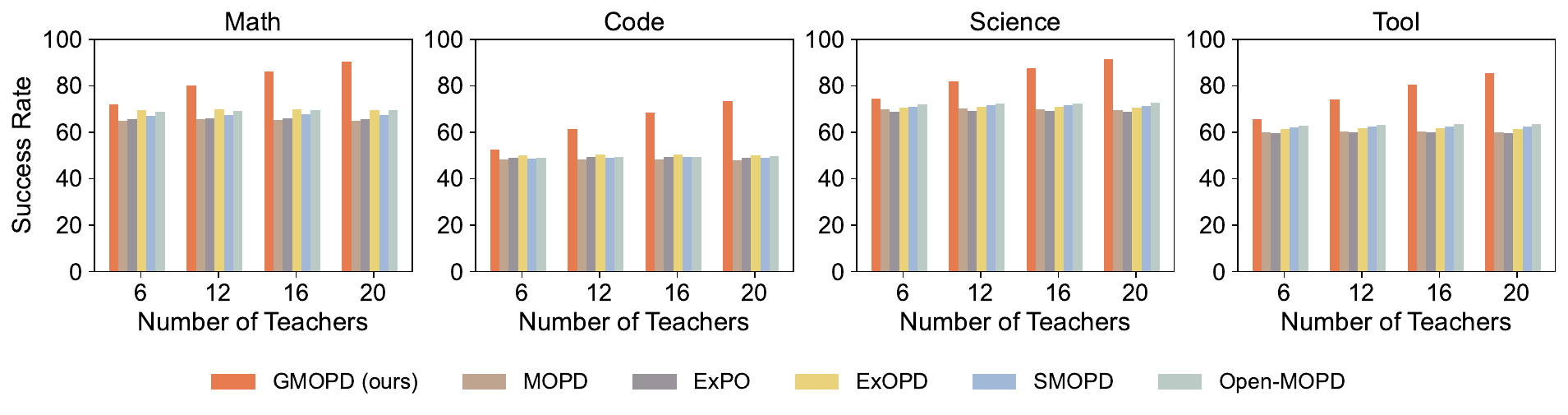}
		\vspace{-.5em}
		\caption{Performance of varying the number of teachers.}
		\label{fig:performance}
	\end{figure}
	
	\paragraph{Scaling behavior.}
	\label{sec:scaling_analysis}
	
	To answer the third question, we evaluate the scalability of MOPD as the number of domain teachers increases. Specifically, we construct a pool of $20$ independently trained teachers and evaluate $D\in\{6,12,16,20\}$ under both fixed-total-budget and fixed-budget-per-teacher settings. As illustrated in \cref{fig:teacher_number_scaling_1,fig:teacher_number_scaling_2}, we find that standard MOPD performs well with only a few teachers, but its average and worst-domain teacher recovery progressively decrease as more teachers are integrated. This degradation remains evident when the training budget per teacher is fixed, indicating that it primarily arises from increasing cross-teacher interference rather than insufficient training data. In contrast, \alg{} maintains substantially higher recovery and exhibits much slower degradation as the number of teachers increases, demonstrating its ability to scale MOPD to a larger collection of heterogeneous domain experts.
	
	In addition, we scale the underlying model across Qwen3-4B, Qwen3-8B, and Qwen3-30B-A3B and reconstruct the corresponding non-thinking domain teachers at each scale. As the model size increases, both the initial student and all post-training methods exhibit clear and consistent performance gains across the six domains. Notably, \alg{} preserves the strongest absolute performance together with higher average and worst-domain recovery at every scale, showing that our method can effectively exploit increasing model capacity across both dense and mixture-of-experts backbones.
	
	\begin{figure}[t]
		\centering
		\vspace{-.5em}
		\includegraphics[width=0.95\linewidth]{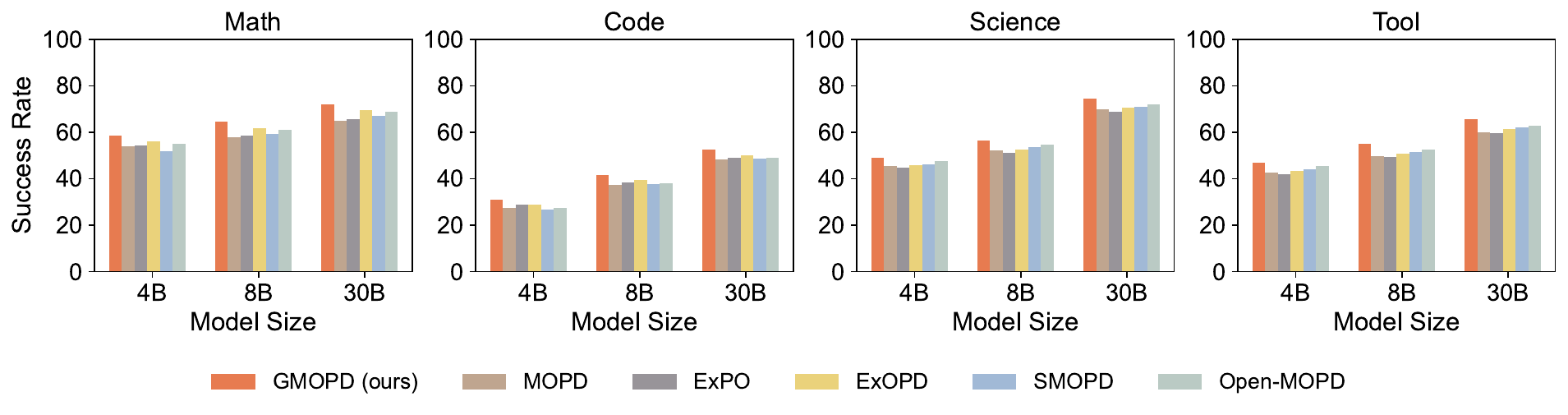}
		\vspace{-.5em}
		\caption{Performance of varying the size of models.}
		\vspace{-.5em}
		\label{fig:teacher_size_scaling}
	\end{figure}
	
	\paragraph{Ablation studies.}
	\label{sec:experiment_ablation}
	
	\begin{wraptable}{r}{0.6\textwidth}
		\vspace{-1.2\baselineskip}
		\centering
		\caption{Ablation studies on key components of \alg{}}
		\vspace{0.5em}
		\label{tab:ablation}
		\scriptsize
		\setlength{\tabcolsep}{2.5pt}
		\vspace{0.35\baselineskip}
		\begin{tabular*}{\linewidth}{@{\extracolsep{\fill}}lcccccc@{}}
			\toprule
			Component & Math & Code & Sci. & IF & Tool & Gen. \\
			\midrule
			Initial & $21.9$ & $17.9$ & $41.7$ & $32.5$ & $40.0$ & $58.0$ \\
			w/o meta obj. & $55.0$ & $28.0$ & $46.8$ & $38.0$ & $44.0$ & $61.0$ \\
			w/o rank gate & $56.2$ & $29.0$ & $47.5$ & $39.5$ & $45.5$ & $62.0$ \\
			\alg{}  & $\mathbf{58.5}$ & $\mathbf{31.0}$ & $\mathbf{49.0}$ & $\mathbf{42.0}$ & $\mathbf{47.0}$ & $\mathbf{63.0}$ \\
			\bottomrule
		\end{tabular*}
		\vspace{-0.7\baselineskip}
	\end{wraptable}
	For the fourth question, we assess the effect of the two key components by ablating them on all benchmarks under the same setting: 1) the \emph{meta objective}; and 2) the \emph{adaptive rank gate}. As illustrated in \cref{tab:ablation}, replacing the \emph{meta objective} with the immediate MOPD objective prevents the student from being explicitly optimized for its performance after teacher-specific adaptation. Consequently, the resulting initialization is less compatible with the different teacher-specific update directions, leading to lower average recovery and more severe degradation on the worst-performing domain. Removing the \emph{adaptive rank gate} while retaining the same meta objective instead adapts the full LoRA matrices $A$ and $B$ for every teacher. This exposes the shared low-rank subspace to all teacher-specific updates, increasing cross-teacher interference and causing a larger maximum teacher--student KL. In contrast, \alg{} uses the meta objective to learn a shared student that can rapidly adapt to every teacher, while the adaptive rank gate confines each teacher-specific update to compatible rank components, thereby improving both average and worst-domain recovery.
	
	\paragraph{Effect of LoRA rank.}
	\label{sec:rank_sensitivity}
	\begin{wraptable}{r}{0.6\textwidth}
		\vspace{-1.2\baselineskip}
		\centering
		\caption{Performance under different ranks.}
		\vspace{0.5em}
		\label{tab:rank_sensitivity}
		\scriptsize
		\setlength{\tabcolsep}{2.5pt}
		\vspace{0.35\baselineskip}
		\begin{tabular*}{\linewidth}{@{\extracolsep{\fill}}ccccccc@{}}
			\toprule
			Rank & Math & Code & Sci. & IF & Tool & Gen. \\
			\midrule
			$r=8$ & $52.8$ & $26.0$ & $45.6$ & $36.8$ & $43.0$ & $60.0$ \\
			$r=16$ & $54.8$ & $27.5$ & $46.5$ & $38.2$ & $44.2$ & $61.0$ \\
			$r=32$ & $56.8$ & $29.2$ & $47.7$ & $40.2$ & $45.8$ & $62.2$ \\
			$r=64$ & $\mathbf{58.5}$ & $\mathbf{31.0}$ & $\mathbf{49.0}$ & $\mathbf{42.0}$ & $\mathbf{47.0}$ & $\mathbf{63.0}$ \\
			$r=128$ & $58.2$ & $30.7$ & $48.8$ & $41.6$ & $46.7$ & $62.8$ \\
			\bottomrule
		\end{tabular*}
		\vspace{-0.7\baselineskip}
	\end{wraptable}
	To answer the fourth question, we vary the LoRA rank over $r\!\in\!\{8,16,32,64,128\}$. As shown in \cref{tab:rank_sensitivity}, increasing the rank from $8$ to $64$ consistently improves all six domains, indicating that an overly small low-rank subspace cannot accommodate the heterogeneous capabilities of multiple teachers. Further increasing the rank to $128$ results in a slight performance decrease, as the enlarged shared subspace introduces redundant and potentially conflicting adaptation directions.
	
	\section{Conclusion and Limitation}
	\label{sec:conclusion}
	
	In this paper, we propose a novel meta-MOPD method that integrates multiple domain-specialized teachers into a single deployable student, aiming to preserve cross-domain capabilities while mitigating teacher conflict and catastrophic forgetting. By formulating MOPD as a meta-learning problem and selectively adapting teacher-relevant LoRA ranks through an adaptive gate, \alg{} enables the student to maintain teacher--student distributional overlap, preserve its ability to acquire specialized knowledge, and compose complementary improvements across teachers. Extensive experiments corroborate the effectiveness of \alg{} in alleviating the teacher-strengthening paradox, improving teacher recovery across diverse domains and model scales, and scaling to a larger collection of heterogeneous teachers. A limitation of \alg{} lies in its reliance on a sufficiently expressive shared low-rank basis across teachers, which is crucial for isolating teacher-specific adaptation through rank gating but can be difficult to satisfy when teachers originate from substantially different initializations or exhibit highly incompatible reasoning patterns.
	
	\clearpage
	\section*{AI use statement}
	We use large language models (LLMs) as an assistive tool for polishing the writing, monitoring the process of experiments, and providing feedback on experiments. All content generated by LLMs was carefully reviewed, verified, and, where necessary, revised by the authors. The authors take full responsibility for the correctness and integrity of the final manuscript.
	
	\section*{Reproducibility statement}
	The full algorithmic details of \alg{} are presented in the main paper, with additional implementation details and hyperparameter settings included in \cref{sec:experiments}. For theoretical results, we include complete proofs in \cref{sec:meta_gate_analysis}.
	
	\bibliography{ref}

@article{li2024matryoshka,
	title={Matryoshka: Learning to drive black-box {LLMs} with {LLMs}},
	author={Li, Changhao and Zhuang, Yuchen and Qiang, Rushi and Sun, Haotian and Dai, Hanjun and Zhang, Chao and Dai, Bo},
	journal={arXiv preprint arXiv:2410.20749},
	year={2024}
}

@article{zhang2024autolora,
	title={Autolora: Automatically tuning matrix ranks in low-rank adaptation based on meta learning},
	author={Zhang, Ruiyi and Qiang, Rushi and Somayajula, Sai Ashish and Xie, Pengtao},
	journal={arXiv preprint arXiv:2403.09113},
	year={2024}
}

@inproceedings{yue2024momentum,
	title={Momentum-based federated reinforcement learning with interaction and communication efficiency},
	author={Yue, Sheng and Hua, Xingyuan and Chen, Lili and Ren, Ju},
	booktitle={IEEE Conference on Computer Communications},
	pages={1131--1140},
	year={2024},
	organization={IEEE}
}

@article{jiang2025fedhpd,
	title={{FedHPD}: Heterogeneous Federated Reinforcement Learning via Policy Distillation},
	author={Jiang, Wenzheng and Wang, Ji and Zhang, Xiongtao and Bao, Weidong and Tan, Cheston and Fan, Flint Xiaofeng},
	journal={arXiv preprint arXiv:2502.00870},
	year={2025}
}

@inproceedings{ouyang2022training,
	title={Training language models to follow instructions with human feedback},
	author={Ouyang, Long and Wu, Jeffrey and Jiang, Xu and Almeida, Diogo and Wainwright, Carroll and Mishkin, Pamela and Zhang, Chong and Agarwal, Sandhini and Slama, Katarina and Ray, Alex and others},
	booktitle={Advances in Neural Information Processing Systems},
	volume={35},
	pages={27730--27744},
	year={2022}
}

@inproceedings{hu2022lora,
	title={{LoRA}: Low-Rank Adaptation of Large Language Models},
	author={Hu, Edward J and Shen, Yelong and Wallis, Phillip and Allen-Zhu, Zeyuan and Li, Yuanzhi and Wang, Shean and Wang, Lu and Chen, Weizhu},
	booktitle={International Conference on Learning Representations},
	year={2022}
}

@article{guo2025deepseek,
	title={{Deepseek-R1}: Incentivizing reasoning capability in {LLMs} via reinforcement learning},
	author={Guo, Daya and Yang, Dejian and Zhang, Haowei and Song, Junxiao and Wang, Peiyi and Zhu, Qihao and Xu, Runxin and Zhang, Ruoyu and Ma, Shirong and Bi, Xiao and others},
	journal={arXiv preprint arXiv:2501.12948},
	year={2025}
}

@inproceedings{ye2024openfedllm,
	title={Openfedllm: Training large language models on decentralized private data via federated learning},
	author={Ye, Rui and Wang, Wenhao and Chai, Jingyi and Li, Dihan and Li, Zexi and Xu, Yinda and Du, Yaxin and Wang, Yanfeng and Chen, Siheng},
	booktitle={ACM Special Interest Group on Knowledge Discovery and Data Mining},
	pages={6137--6147},
	year={2024}
}

@article{williams1992simple,
	title={Simple statistical gradient-following algorithms for connectionist reinforcement learning},
	author={Williams, Ronald J},
	journal={Machine Learning},
	volume={8},
	number={3},
	pages={229--256},
	year={1992},
	publisher={Springer}
}

@inproceedings{shen2019hessian,
	title={Hessian aided policy gradient},
	author={Shen, Zebang and Ribeiro, Alejandro and Hassani, Hamed and Qian, Hui and Mi, Chao},
	booktitle={International Conference on Machine Learning},
	pages={5729--5738},
	year={2019},
	organization={PMLR}
}

@inproceedings{park2019relational,
	title={Relational knowledge distillation},
	author={Park, Wonpyo and Kim, Dongju and Lu, Yan and Cho, Minsu},
	booktitle={IEEE/CVF Conference on Computer Vision and Pattern Recognition},
	pages={3967--3976},
	year={2019}
}

@inproceedings{fan2025fedmkt,
	title={{FedMKT}: Federated Mutual Knowledge Transfer for Large and Small Language Models},
	author={Fan, Tao and Ma, Guoqiang and Kang, Yan and Gu, Hanlin and Song, Yuanfeng and Fan, Lixin and Chen, Kai and Yang, Qiang},
	booktitle={International Conference on Computational Linguistics},
	pages={243--255},
	year={2025}
}

@article{shao2024deepseekmath,
	title={Deepseekmath: Pushing the limits of mathematical reasoning in open language models},
	author={Shao, Zhihong and Wang, Peiyi and Zhu, Qihao and Xu, Runxin and Song, Junxiao and Bi, Xiao and Zhang, Haowei and Zhang, Mingchuan and Li, YK and Wu, Yang and others},
	journal={arXiv preprint arXiv:2402.03300},
	year={2024}
}

@article{yu2025dapo,
	title={{DAPO}: An open-source {LLM} reinforcement learning system at scale},
	author={Yu, Qiying and Zhang, Zheng and Zhu, Ruofei and Yuan, Yufeng and Zuo, Xiaochen and Yue, Yu and Dai, Weinan and Fan, Tiantian and Liu, Gaohong and Liu, Lingjun and others},
	journal={arXiv preprint arXiv:2503.14476},
	year={2025}
}

@article{zhou2025memento,
	title={Memento: Fine-tuning {LLM} agents without fine-tuning {LLMs}},
	author={Zhou, Huichi and Chen, Yihang and Guo, Siyuan and Yan, Xue and Lee, Kin Hei and Wang, Zihan and Lee, Ka Yiu and Zhang, Guchun and Shao, Kun and Yang, Linyi and others},
	journal={arXiv preprint arXiv:2508.16153},
	year={2025}
}

@inproceedings{kumar2025training,
	title={Training Language Models to Self-Correct via Reinforcement Learning},
	author={Kumar, Aviral and Zhuang, Vincent and Agarwal, Rishabh and Su, Yi and Co-Reyes, John D and Singh, Avi and Baumli, Kate and Iqbal, Shariq and Bishop, Colton and Roelofs, Rebecca and others},
	booktitle={International Conference on Learning Representations},
	year={2025}
}

@inproceedings{agarwal2024onpolicy,
	title={On-Policy Distillation of Language Models: Learning from Self-Generated Mistakes},
	author={Agarwal, Rishabh and Vieillard, Nino and Zhou, Yongchao and Stanczyk, Piotr and Ramos, Sabela and Geist, Matthieu and Bachem, Olivier},
	booktitle={International Conference on Learning Representations},
	year={2024}
}

@article{ma2026mopd,
	title={{MOPD}: Multi-Teacher On-Policy Distillation for Capability Integration in {LLM} Post-Training},
	author={Ma, Wenhan and Wei, Jianyu and Zhao, Liang and Zhang, Hailin and Xiao, Bangjun and Li, Lei and Yang, Qibin and Gao, Bofei and Wang, Yudong and Li, Rang and Dong, Jinhao and Sui, Zhifang and Luo, Fuli},
	journal={arXiv preprint arXiv:2606.30406},
	year={2026}
}

@article{gao2026openmopd,
	title={{Open-MOPD}: Diagnosing and Fixing Capability Imbalance in Multi-Teacher On-Policy Distillation},
	author={Gao, Huan-ang and Chi, Haohan and Yan, Yong and Feng, Shiyuan and Wu, Hanlin and Jiang, Zheng and He, Bingxiang and Ma, Wei-Ying and Zhang, Ya-Qin and Zhou, Hao},
	journal={arXiv preprint arXiv:2608.19098},
	year={2026}
}

@article{yang2026gopd,
	title={Learning beyond Teacher: Generalized On-Policy Distillation with Reward Extrapolation},
	author={Yang, Wenkai and Liu, Weijie and Xie, Ruobing and Yang, Kai and Yang, Saiyong and Lin, Yankai},
	journal={arXiv preprint arXiv:2602.12125},
	year={2026}
}

@inproceedings{wortsman2022soups,
	title={Model Soups: Averaging Weights of Multiple Fine-Tuned Models Improves Accuracy without Increasing Inference Time},
	author={Wortsman, Mitchell and Ilharco, Gabriel and Gadre, Samir Yitzhak and Roelofs, Rebecca and Gontijo-Lopes, Raphael and Morcos, Ari S. and Namkoong, Hongseok and Farhadi, Ali and Carmon, Yair and Kornblith, Simon and Schmidt, Ludwig},
	booktitle={International Conference on Machine Learning},
	pages={23965--23998},
	year={2022},
	organization={PMLR}
}

@inproceedings{ilharco2023task,
	title={Editing Models with Task Arithmetic},
	author={Ilharco, Gabriel and Ribeiro, Marco Tulio and Wortsman, Mitchell and Gururangan, Suchin and Schmidt, Ludwig and Hajishirzi, Hannaneh and Farhadi, Ali},
	booktitle={International Conference on Learning Representations},
	year={2023}
}

@inproceedings{yadav2023ties,
	title={{TIES}-Merging: Resolving Interference When Merging Models},
	author={Yadav, Prateek and Tam, Derek and Choshen, Leshem and Raffel, Colin and Bansal, Mohit},
	booktitle={Advances in Neural Information Processing Systems},
	volume={36},
	year={2023}
}

@inproceedings{yu2024dare,
	title={Language Models are Super Mario: Absorbing Abilities from Homologous Models as a Free Lunch},
	author={Yu, Le and Yu, Bowen and Yu, Haiyang and Huang, Fei and Li, Yongbin},
	booktitle={International Conference on Machine Learning},
	pages={57755--57775},
	year={2024},
	organization={PMLR}
}

@article{wang2026smopd,
	title={{SMOPD}: Multi-Reward Reinforcement Learning via Specialize-and-Merge Online Policy Distillation},
	author={Wang, Wen and Bao, Jiahua and Tu, Yongsiqi and Liu, Yihao and Zhou, Haotian and Ma, Haoxuan and Zhou, Mengyu and Fan, Wenkui and He, Junwei and Jiang, Xiaoxi and Jiang, Guanjun},
	journal={arXiv preprint arXiv:2608.03092},
	year={2026}
}

@article{li2026rethinkingopd,
	title={Rethinking On-Policy Distillation of Large Language Models: Phenomenology, Mechanism, and Recipe},
	author={Li, Yaxuan and Zuo, Yuxin and He, Bingxiang and Zhang, Jinqian and Xiao, Chaojun and Qian, Cheng and Yu, Tianyu and Gao, Huan-ang and Yang, Wenkai and Liu, Zhiyuan and Ding, Ning},
	journal={arXiv preprint arXiv:2604.13016},
	year={2026}
}

@article{zhao2026self,
	title={Self-Distilled Reasoner: On-Policy Self-Distillation for Large Language Models},
	author={Zhao, Siyan and Xie, Zhihui and Liu, Mengchen and Huang, Jing and Pang, Guan and Chen, Feiyu and Grover, Aditya},
	journal={arXiv preprint arXiv:2601.18734},
	year={2026}
}

@article{zhang2026opsdl,
	title={{OPSDL}: On-Policy Self-Distillation for Long-Context Language Models},
	author={Zhang, Xinsen and Ding, Zhenkai and Pan, Tianjun and Yang, Run and Kang, Chun and Xiong, Xue and Gu, Jingnan},
	journal={arXiv preprint arXiv:2604.17535},
	year={2026}
}

@article{li2026uopsd,
	title={On-Policy Self-Distillation without Any Supervision},
	author={Li, Yijiang and Wang, Bingyang and Liang, Yijun and Tian, Yunjie and Fu, Di and Vasconcelos, Nuno},
	journal={arXiv preprint arXiv:2608.06296},
	year={2026}
}

@article{kaur2026rethinkingopsd,
	title={Rethinking On-Policy Self-Distillation for Thinking Models},
	author={Kaur, Simran and Ri, Narutatsu and He, Yinghui and Fowl, Liam and Arora, Sanjeev},
	journal={arXiv preprint arXiv:2607.05184},
	year={2026}
}

@inproceedings{sheng2025hybridflow,
	title={HybridFlow: A Flexible and Efficient {RLHF} Framework},
	author={Sheng, Guangming and Zhang, Chi and Ye, Zilingfeng and Wu, Xibin and Zhang, Wang and Zhang, Ru and Peng, Yanghua and Lin, Haibin and Wu, Chuan},
	booktitle={European Conference on Computer Systems},
	year={2025},
	doi={10.1145/3689031.3696075}
}

@inproceedings{zheng2025expo,
	title={Model Extrapolation Expedites Alignment},
	author={Zheng, Chujie and Wang, Ziqi and Ji, Heng and Huang, Minlie and Peng, Nanyun},
	booktitle={Annual Meeting of the Association for Computational Linguistics},
	pages={1025--1041},
	year={2025},
	doi={10.18653/v1/2025.acl-long.51}
}

@article{matena2022merging,
	title={Merging models with fisher-weighted averaging},
	author={Matena, Michael S and Raffel, Colin},
	journal={Advances in Neural Information Processing Systems},
	volume={35},
	pages={17703--17716},
	year={2022}
}

@article{jin2022dataless,
	title={Dataless knowledge fusion by merging weights of language models},
	author={Jin, Xisen and Ren, Xiang and Preotiuc-Pietro, Daniel and Cheng, Pengxiang},
	journal={arXiv preprint arXiv:2212.09849},
	year={2022}
}

@article{ortiz2023task,
	title={Task arithmetic in the tangent space: Improved editing of pre-trained models},
	author={Ortiz-Jimenez, Guillermo and Favero, Alessandro and Frossard, Pascal},
	journal={Advances in Neural Information Processing Systems},
	volume={36},
	pages={66727--66754},
	year={2023}
}

@inproceedings{yang2024adamerging,
	title={Adamerging: Adaptive model merging for multi-task learning},
	author={Yang, Enneng and Wang, Zhenyi and Shen, Li and Liu, Shiwei and Guo, Guibing and Wang, Xingwei and Tao, Dacheng},
	booktitle={International Conference on Learning Representations},
	volume={2024},
	pages={22743--22763},
	year={2024}
}

@inproceedings{yang2024self,
	title={Self-distillation bridges distribution gap in language model fine-tuning},
	author={Yang, Zhaorui and Pang, Tianyu and Feng, Haozhe and Wang, Han and Chen, Wei and Zhu, Minfeng and Liu, Qian},
	booktitle={Proceedings of the 62nd Annual Meeting of the Association for Computational Linguistics (Volume 1: Long Papers)},
	pages={1028--1043},
	year={2024}
}

@article{shenfeld2026self,
	title={Self-Distillation Enables Continual Learning},
	author={Shenfeld, Idan and Damani, Mehul and H{\"u}botter, Jonas and Agrawal, Pulkit},
	journal={arXiv preprint arXiv:2601.19897},
	year={2026}
}

@inproceedings{qi2025context,
	title={In-Context Editing: Learning Knowledge from Self-Induced Distributions},
	author={Qi, Siyuan and Yang, Bangcheng and Jiang, Kailin and Wang, Xiaobo and Li, Jiaqi and Zhong, Yifan and Yang, Yaodong and Zheng, Zilong},
	booktitle={The Thirteenth International Conference on Learning Representations},
	year={2025}
}

@article{hubotter2026reinforcement,
	title={Reinforcement Learning via Self-Distillation},
	author={H{\"u}botter, Jonas and L{\"u}beck, Frederike and Behric, Lejs and Baumann, Anton and Bagatella, Marco and Marta, Daniel and Hakimi, Ido and Shenfeld, Idan and Buening, Thomas Kleine and Guestrin, Carlos and others},
	journal={arXiv preprint arXiv:2601.20802},
	year={2026}
}

@inproceedings{xu2024speculative,
	title={Speculative Knowledge Distillation: Bridging the Teacher-Student Gap Through Interleaved Sampling},
	author={Xu, Wenda and Han, Rujun and Wang, Zifeng and Le, Long and Madeka, Dhruv and Li, Lei and Wang, William Yang and Agarwal, Rishabh and Lee, Chen-Yu and Pfister, Tomas},
	booktitle={The Thirteenth International Conference on Learning Representations},
	year={2024}
}

@inproceedings{gu2024minillm,
	title={{MiniLLM}: Knowledge Distillation of Large Language Models},
	author={Gu, Yuxian and Dong, Li and Wei, Furu and Huang, Minlie},
	booktitle={The Twelfth International Conference on Learning Representations},
	year={2024}
}

@article{xiao2026mimo,
	title={Mimo-v2-flash technical report},
	author={Xiao, Bangjun and Xia, Bingquan and Yang, Bo and Gao, Bofei and Shen, Bowen and Zhang, Chen and He, Chenhong and Lou, Chiheng and Luo, Fuli and Wang, Gang and others},
	journal={arXiv preprint arXiv:2601.02780},
	year={2026}
}

@misc{maa_aime_2026,
	author       = {{Mathematical Association of America}},
	title        = {{American Invitational Mathematics Examination (AIME)}},
	year         = {2026},
	howpublished = {\url{https://maa.org/maa-invitational-competitions/}},
	note         = {Accessed: 2026-05-07}
}

@inproceedings{jain2025livecodebench,
	title={{LiveCodeBench}: Holistic and contamination free evaluation of large language models for code},
	author={Jain, Naman and Gu, Alex and Li, Wen-Ding and Yan, Fanjia and Zhang, Tianjun and Wang, Sida and Solar-Lezama, Armando and Sen, Koushik and Stoica, Ion},
	booktitle={International Conference on Learning Representations},
	volume={2025},
	pages={58791--58831},
	year={2025}
}

@inproceedings{rein2023gpqa,
	title={{GPQA}: A Graduate-Level Google-Proof Q\&A Benchmark},
	author={Rein, David and Hou, Betty Li and Stickland, Asa Cooper and Petty, Jackson and Pang, Richard Yuanzhe and Dirani, Julien and Michael, Julian and Bowman, Samuel R},
	booktitle={First Conference on Language Modeling},
	year={2023}
}

@article{pyatkin2026generalizing,
	title={Generalizing verifiable instruction following},
	author={Pyatkin, Valentina and Malik, Saumya and Graf, Victoria and Ivison, Hamish and Huang, Shengyi and Dasigi, Pradeep and Lambert, Nathan and Hajishirzi, Hanna},
	journal={Advances in Neural Information Processing Systems},
	volume={38},
	year={2026}
}

@article{wang2024mmlu,
	title={Mmlu-pro: A more robust and challenging multi-task language understanding benchmark},
	author={Wang, Yubo and Ma, Xueguang and Zhang, Ge and Ni, Yuansheng and Chandra, Abhranil and Guo, Shiguang and Ren, Weiming and Arulraj, Aaran and He, Xuan and Jiang, Ziyan and others},
	journal={Advances in Neural Information Processing Systems},
	volume={37},
	pages={95266--95290},
	year={2024}
}

@inproceedings{patil2025bfcl,
	title={The Berkeley Function Calling Leaderboard (BFCL): From Tool Use to Agentic Evaluation of Large Language Models}, 
	author={Patil, Shishir G. and Mao, Huanzhi and Cheng-Jie Ji, Charlie and Yan, Fanjia and Suresh, Vishnu and Stoica, Ion and E. Gonzalez, Joseph},
	booktitle={Forty-second International Conference on Machine Learning},
	year={2025},
}

@article{yue2024momentumton,
	title={Momentum-based contextual federated reinforcement learning},
	author={Yue, Sheng and Hua, Xingyuan and Deng, Yongheng and Chen, Lili and Ren, Ju and Zhang, Yaoxue},
	journal={IEEE Transactions on Networking},
	volume={33},
	number={2},
	pages={865--880},
	year={2024},
	publisher={IEEE}
}

@inproceedings{yue2024federated,
	title={Federated offline policy optimization with dual regularization},
	author={Yue, Sheng and Qin, Zerui and Hua, Xingyuan and Deng, Yongheng and Ren, Ju},
	booktitle={IEEE INFOCOM 2024-IEEE Conference on Computer Communications},
	pages={811--820},
	year={2024},
	organization={IEEE}
}

@article{hua2026context,
	title={Context learning for multi-agent discussion},
	author={Hua, Xingyuan and Yue, Sheng and Li, Xinyi and Zhao, Yizhe and Zhang, Jinrui and Ren, Ju},
	journal={arXiv preprint arXiv:2602.02350},
	year={2026}
}

@article{hua2026learning,
	title={Learning to Explore: Scaling Agentic Reasoning via Exploration-Aware Policy Optimization},
	author={Hua, Xingyuan and Yue, Sheng and Ren, Ju},
	journal={arXiv preprint arXiv:2605.08978},
	year={2026}
}

@article{yue2024ollie,
	title={{OLLIE}: Imitation learning from offline pretraining to online finetuning},
	author={Yue, Sheng and Hua, Xingyuan and Ren, Ju and Lin, Sen and Zhang, Junshan and Zhang, Yaoxue},
	journal={arXiv preprint arXiv:2405.17477},
	year={2024}
}

@article{yue2024leverage,
	title={How to leverage diverse demonstrations in offline imitation learning},
	author={Yue, Sheng and Liu, Jiani and Hua, Xingyuan and Ren, Ju and Lin, Sen and Zhang, Junshan and Zhang, Yaoxue},
	journal={arXiv preprint arXiv:2405.17476},
	year={2024}
}

@inproceedings{wang2023air,
	title={Air-ground spatial crowdsourcing with UAV carriers by geometric graph convolutional multi-agent deep reinforcement learning},
	author={Wang, Yu and Wu, Jingfei and Hua, Xingyuan and Liu, Chi Harold and Li, Guozheng and Zhao, Jianxin and Yuan, Ye and Wang, Guoren},
	booktitle={2023 IEEE 39th International Conference on Data Engineering (ICDE)},
	pages={1790--1802},
	year={2023},
	organization={IEEE}
}
	\bibliographystyle{iclr2027_conference}

	\newpage
	\appendix
	\section{Reformulation of On-Policy Distillation}
	\label{sec:reward}
	
	In this section, we show that OPD can be equivalently formulated as a KL-regularized RL problem. For domain $i$, responses are sampled on-policy from the student $\pi_\theta$, while the teacher $\pi_i$ and reference model $\pi_0$ are fixed. The OPD objective can be rewritten as follows:
	
	\begin{align}
		&\min_\theta\mathcal{J}_{\rm OPD}(\theta)\nonumber\\
		=&\min_\theta\mathbb{E}_{\substack{x\sim\mathcal{D}_i,y\sim\pi_\theta(\cdot| x)}}\left[\KL\!\left(\pi_\theta(y| x)\middle\|\pi_i(y| x)\right)\right]\nonumber\\
		=&\min_\theta\mathbb{E}_{\substack{x\sim\mathcal{D}_i,y\sim\pi_\theta(\cdot| x)}}\left[\log\pi_\theta(y| x)-\log\pi_i(y| x)\right]\nonumber\\
		=&\max_\theta\mathbb{E}_{\substack{x\sim\mathcal{D}_i,y\sim\pi_\theta(\cdot| x)}}\left[\log\pi_i(y| x)-\log\pi_\theta(y| x)\right]\nonumber\\
		=&\max_\theta\mathbb{E}_{\substack{x\sim\mathcal{D}_i,y\sim\pi_\theta(\cdot| x)}}\left[\left(\log\pi_i(y| x)-\log\pi_{\rm ref}(y| x)\right)-\left(\log\pi_\theta(y| x)-\log\pi_{\rm ref}(y| x)\right)\right]\nonumber\\
		=&\max_\theta\mathbb{E}_{\substack{x\sim\mathcal{D}_i,y\sim\pi_\theta(\cdot| x)}}\left[\log\frac{\pi_i(y| x)}{\pi_{\rm ref}(y| x)}-\KL(\pi_\theta(y| x)\|\pi_{\rm ref}(y| x))\right].
	\end{align}
	
	Therefore, minimizing the reverse KL between the student and teacher is equivalent to maximizing an RL objective whose reward is $r_i(x,y)=\log\frac{\pi_i(y| x)}{\pi_{\rm ref}(y| x)}$, together with a KL regularization term between the student and the reference model. Accordingly, OPD can be directly regarded as a KL-regularized RL problem, where the student serves as the policy and the teacher provides the reward signal.
	
	\section{Theoretical Analysis}
	\label{sec:meta_gate_analysis}
	
	This appendix establishes the connection between the base-referenced OPD reward, trajectory-level teacher overlap, and the gate learned by the one-step meta objective. We assume that the student and all teachers have common support over complete responses. A maximum response length $L$ is required only when converting a token-level policy-KL bound into a trajectory-level bound.
	
	\subsection{The Gate Objective Certifies Teacher Overlap}
	
	Let $\theta^0=\theta(\omega;W_0,A,B)$ and $\theta^i=\theta(\omega_i;W_0,A,B)$. We measure the overlap between a gated student and teacher $i$ by their common trajectory probability mass
	\begin{align}
		\mathbb{E}_{x\sim\mathcal{D}_i}
		\left[
		\sum_y
		\min\{P_{\theta^q}(y| x),P_i(y| x)\}
		\right].
		\label{eq:trajectory_overlap}
	\end{align}
	This coefficient lies in $[0,1]$ and equals one only when the two trajectory distributions coincide.
	
	\begin{proposition}[A posteriori gate-overlap guarantee]
		\label{prop:teacher_overlap}
		For every teacher $i$, we have:
		\begin{align}
			\operatorname{Ov}_i(\theta^i)
			&\ge 1-\sqrt{\frac{\varepsilon_i^{\rm ad}}{2}},
			&
			\operatorname{Ov}_i(\theta^0)
			&\ge 1-\sqrt{\frac{\varepsilon_i^0}{2}}.
			\label{eq:teacher_overlap_bound}
		\end{align}
		The corresponding weighted-average bounds are given by \cref{eq:main_average_overlap_bound}.
	\end{proposition}
	
	\begin{proof}
		By applying \cref{eq:direct_meta_mopd_objective} to the gate parameterization, the two terms of \cref{eq:meta_gate_objective} expand as:
		\begin{align}
			f(\omega;W_0,A,B)
			&=\sum_{k=1}^{D}\rho_k f_k(\theta^k),
			\nonumber\\
			f(A,B;W_0,\omega)\big|_{\eta=0}
			&=\sum_{k=1}^{D}\rho_k f_k(\theta^0).
			\label{eq:gate_objective_expansion}
		\end{align}
		For $q\in\{0,i\}$ and every prompt $x$, we have
		\begin{align}
			\sum_y\min\{P_{\theta^q}(y| x),P_i(y| x)\}
			=1-\TV\!\left(P_{\theta^q}(\cdot| x),P_i(\cdot| x)\right).
		\end{align}
		Pinsker's inequality and Jensen's inequality imply:
		\begin{align}
			\mathbb{E}_{x}\TV(P_{\theta^q},P_i)
			&\le
			\mathbb{E}_{x}
			\sqrt{\frac{1}{2}\KL(P_{\theta^q}\|P_i)}
			\le
			\sqrt{\frac{1}{2}\mathbb{E}_{x}\KL(P_{\theta^q}\|P_i)}
			=\sqrt{\frac{f_i(\theta^q)}{2}}.
		\end{align}
		Substituting $f_i(\theta^i)=\varepsilon_i^{\rm ad}$ and $f_i(\theta^0)=\varepsilon_i^0$ proves \cref{eq:teacher_overlap_bound}. Finally, weighting the total-variation inequalities by $\rho_i$, summing over teachers, and applying Jensen's inequality give:
		\begin{align}
			\sum_i\rho_i\operatorname{Ov}_i(\theta^i)
			&\ge1-\sqrt{\frac{1}{2}\sum_i\rho_i\varepsilon_i^{\rm ad}}
			=1-\sqrt{\frac{F_{\rm ad}}{2}},
			\nonumber\\
			\sum_i\rho_i\operatorname{Ov}_i(\theta^0)
			&\ge1-\sqrt{\frac{1}{2}\sum_i\rho_i\varepsilon_i^0}
			=1-\sqrt{\frac{F_0}{2}}.
		\end{align}
		Hence we complete the proof.
	\end{proof}
	
	The result does not require fixed-length responses because it is stated directly in terms of complete-response trajectory KL. It is an a posteriori certificate: lower attained per-teacher or aggregate OPD losses imply tighter overlap bounds, but stationarity of the gate objective alone does not imply that these losses are small.
	
	\subsection{Gate Adaptation Is Low-Dimensional}
	
	For a fixed shared rank bank $A,B$, let $u_i\doteq\nabla_\omega f_i(\theta(\omega;W_0,A,B))$ and $\Delta\omega_i\doteq\omega_i-\omega$. By the teacher-specific gate update $\omega_i=\omega-\eta u_i$, we have:
	\begin{align}
		\Delta\omega_i=-\eta u_i,
		\qquad
		\|\Delta\omega_i\|_2=\eta\|u_i\|_2.
		\label{eq:gated_rank_block_change}
	\end{align}
	
	\begin{proposition}[Low-dimensional gated displacement]
		\label{prop:gated_lora_displacement}
		For one adapted linear layer, gate-only adaptation induces:
		\begin{align}
			\Delta W_i
			&=B\operatorname{diag}(\Delta\omega_i)A,
			\nonumber\\
			\|\Delta W_i\|_F
			&\le
			\eta\|u_i\|_2
			\left(\sum_{q=1}^{r}\|b_q\|_2^2\|a_q\|_2^2\right)^{1/2}.
			\label{eq:gated_lora_norm_bound}
		\end{align}
		Thus, the inner update has only $r$ adaptable variables, irrespective of the number of entries in $A$ and $B$.
	\end{proposition}
	
	\begin{proof}
		Subtracting the two gated LoRA weights gives $\Delta W_i=\sum_q\Delta\omega_{i,q}b_qa_q^\top$. The triangle inequality followed by Cauchy--Schwarz yields $\|\Delta W_i\|_F\le\|\Delta\omega_i\|_2(\sum_q\|b_q\|_2^2\|a_q\|_2^2)^{1/2}$. Substituting \cref{eq:gated_rank_block_change} proves the result.
	\end{proof}
	
	This result formalizes the computational role of the original adaptive rank gate in MOPD: teacher specialization is performed in the rank dimension, while the much larger shared matrices remain unchanged during the inner step.
	
	\subsection{Gate-Step OPD Improvement and Drift Control}
	
	For teacher $i$, define the gate-restricted loss $\phi_i(\omega)\doteq f_i(\theta(\omega;W_0,A,B))$, the gate gradient $u_i\doteq\nabla\phi_i(\omega)$, and the shorthand $\pi_\nu\doteq\pi_{\theta(\nu;W_0,A,B)}$. The actual inner update of \cref{eq:meta_gate_objective} is $\omega_i=\omega-\eta u_i$. We assume that $\phi_i$ is $\beta_i$-smooth and that the policy is locally KL-smooth in the rank gate:
	\begin{align}
		\phi_i(\omega')
		&\le\phi_i(\omega)
		+\langle\nabla\phi_i(\omega),\omega'-\omega\rangle
		+\frac{\beta_i}{2}\|\omega'-\omega\|_2^2,
		\label{eq:gate_loss_smoothness}\\
		\max_s\KL\!\left(
		\pi_\omega(\cdot| s)
		\middle\|
		\pi_{\omega+\Delta\omega}(\cdot| s)
		\right)
		&\le\frac{L_\omega}{2}\|\Delta\omega\|_2^2.
		\label{eq:gate_kl_smoothness}
	\end{align}
	
	\begin{proposition}[Gate-step OPD improvement with an explicit drift bound]
		\label{prop:gate_step_improvement}
		Suppose $\omega_i\in[0,1]^r$. For any $\delta>0$ and $u_i\ne0$, if
		\begin{align}
			0<\eta\le
			\min\left\{
			\frac{1}{\beta_i},
			\sqrt{\frac{2\delta}{L_\omega\|u_i\|_2^2}}
			\right\},
			\label{eq:appendix_gate_stepsize}
		\end{align}
		then the gate-adapted policy satisfies:
		\begin{align}
			\max_s\KL\!\left(
			\pi_\omega(\cdot| s)
			\middle\|
			\pi_{\omega_i}(\cdot| s)
			\right)
			&\le\delta,
			\label{eq:appendix_gate_trust_region}\\
			\mathcal{J}_i(\theta^i)-\mathcal{J}_i(\theta^0)
			&\ge
			\eta\left(1-\frac{\beta_i\eta}{2}\right)\|u_i\|_2^2
			\ge\frac{\eta}{2}\|u_i\|_2^2\ge0.
			\label{eq:appendix_gate_return_improvement}
		\end{align}
		When $u_i=0$, $\omega_i=\omega$, so the return bound holds with equality and the induced KL is zero.
	\end{proposition}
	
	\begin{proof}
		Substitute $\omega_i-\omega=-\eta u_i$ into \cref{eq:gate_loss_smoothness} to obtain:
		\begin{align}
			\phi_i(\omega_i)
			&\le
			\phi_i(\omega)
			-\eta\|u_i\|_2^2
			+\frac{\beta_i\eta^2}{2}\|u_i\|_2^2.
			\label{eq:gate_descent_lemma}
		\end{align}
		Because $\mathcal{J}_i=-f_i=-\phi_i$ and $\eta\le1/\beta_i$, rearranging gives \cref{eq:appendix_gate_return_improvement}. Moreover, \cref{eq:gate_kl_smoothness} and \cref{eq:gated_rank_block_change} give:
		\begin{align}
			\max_s\KL\!\left(
			\pi_\omega(\cdot| s)
			\middle\|
			\pi_{\omega_i}(\cdot| s)
			\right)
			\le\frac{L_\omega\eta^2}{2}\|u_i\|_2^2.
		\end{align}
		The second part of \cref{eq:appendix_gate_stepsize} makes the right-hand side at most $\delta$.
	\end{proof}
	
	\begin{corollary}[Cross-teacher retention after gate adaptation]
		\label{cor:cross_teacher_retention}
		Under \cref{eq:appendix_gate_stepsize}, for every adapted teacher $i$ and every teacher $j$, we have:
		\begin{align}
			\mathbb{E}_{x\sim\mathcal{D}_j}
			\left[
			\sum_y\min\{P_{\theta^i}(y| x),P_j(y| x)\}
			\right]
			\ge
			1-\sqrt{\frac{\varepsilon_j^0}{2}}
			-\sqrt{\frac{L\delta}{2}}.
			\label{eq:appendix_cross_teacher_overlap}
		\end{align}
	\end{corollary}
	
	\begin{proof}
		The chain rule for trajectory KL and \cref{eq:appendix_gate_trust_region} imply, for prompts from $\mathcal{D}_j$,
		\begin{align}
			\mathbb{E}_{x\sim\mathcal{D}_j}
			\KL\!\left(P_{\theta^0}(\cdot| x)\middle\|P_{\theta^i}(\cdot| x)\right)
			\le L\delta.
		\end{align}
		Pinsker's inequality then gives $\mathbb{E}_x\TV(P_{\theta^0},P_{\theta^i})\le\sqrt{L\delta/2}$. Meanwhile, \cref{eq:teacher_overlap_bound} gives $\mathbb{E}_x\TV(P_{\theta^0},P_j)\le\sqrt{\varepsilon_j^0/2}$. Applying the triangle inequality for total variation and using common mass $=1-\TV$ proves \cref{eq:appendix_cross_teacher_overlap}.
	\end{proof}
	
	The proposition applies to the exact inner step used by adaptive rank gating. It shows that the same scalar stepsize controls the policy displacement, preserves overlap with all remaining teachers, and guarantees improvement of the teacher-specific OPD return; the zero-step term separately keeps the unadapted shared student optimized on the complete teacher mixture. This is an improvement guarantee for the teacher-induced KL-regularized OPD return, not for the original environment return unless an additional relationship between the two rewards is assumed.
	
	\clearpage
	\section{Experiment Setup}
	\label{sec:appendix_experiment_setup}
	
	\subsection{Environments and Teachers}
	\label{sec:appendix_environments}
	
	We evaluate our method on six domains with 6 benchmarks, which cover heterogeneous reasoning and agent capabilities.
	\begin{itemize}[leftmargin=*,nosep]
		\item \textbf{AIME25}~\citep{maa_aime_2026}, a benchmark of challenging competition problems that evaluates mathematical reasoning and exact-answer problem solving. The teacher is trained on DAPO-Math-17K with rule-based answer equivalence as reward.
		\item \textbf{LiveCodeBench v6}~\citep{jain2025livecodebench}, a contamination-controlled benchmark of recently released programming problems that evaluates code reasoning and executable solution generation. The teacher is trained on the LiveCodeBench-decontaminated DeepScaler-24K split with sandboxed unit tests as reward.
		\item \textbf{GPQA-Diamond}~\citep{rein2023gpqa}, a benchmark of graduate-level science questions that requires expert knowledge and multi-step reasoning. The teacher is trained on verifier-backed science prompts disjoint from the evaluation split.
		\item \textbf{IFBench}~\citep{pyatkin2026generalizing}, a benchmark of precise instruction following under verifiable format, length, lexical, and compositional constraints. The teacher is trained on Nemotron-IF-RL-46K with executable constraint verifiers.
		\item \textbf{BFCL-v4}~\citep{patil2025bfcl}, a benchmark of tool selection, argument construction, and multi-step function calling. The teacher is trained on Nemotron RL function-calling prompts with exact tool-execution feedback.
		\item \textbf{MMLU-Pro}~\citep{wang2024mmlu}, a broad-coverage benchmark that evaluates general knowledge and reasoning across diverse subjects. The teacher is trained on a disjoint multiple-choice reasoning split with exact-answer reward.
	\end{itemize}
	We initialize student and teachers from the same checkpoint $\pi_0$. Each teacher starts from $\pi_0$ and is optimized with GRPO only on its own domain. We save a checkpoint every 50 optimizer steps and select the main checkpoint on held-out validation data.
	
	For teacher-number scaling, we construct a pool of 20 verifier-backed specialists: four mathematical teachers (Algebra, Geometry, Combinatorics, Calculus), four code teachers (Algorithms, Systems, Debugging, Testing), and three teachers for each of science reasoning (Physics, Chemistry, Biology), instruction following (Format, Priority, Refusal), tool use (Calling, Orchestration, Parsing), and general reasoning (Logic, Commonsense, Decomposition). Every specialist uses disjoint RL and evaluation prompts and is selected at the same quantile of normalized validation improvement.
	
	\subsection{Baselines}
	
	We test our method against five baselines. We implement them based on their publicly available implementations.
	\begin{itemize}[leftmargin=*,nosep]
		\item \textbf{MOPD}~\citep{ma2026mopd}, which samples trajectories from the student and routes them to the corresponding frozen teacher for token-level reverse-KL optimization.
		\item \textbf{ExPO}~\citep{zheng2025expo}, a training-free weight-extrapolation baseline. Following its multi-teacher implementation, we first average all domain-teacher parameters and then extrapolate the merged update direction away from the shared initialization; the extrapolation coefficient is selected on the development set.
		\item \textbf{ExOPD}~\citep{yang2026gopd}, which uses generalized OPD with a reward-extrapolation coefficient greater than one to amplify the teacher-induced reward on student-generated trajectories.
		\item \textbf{SMOPD}~\citep{wang2026smopd}, a two-stage specialize-and-merge method that first trains reward-specialized teachers and then integrates them through online policy distillation.
		\item \textbf{Open-MOPD}~\citep{gao2026openmopd}, a principled framework incorporating token-share balancing, gap-aware dynamic budget allocation, and student reward, which systematically restores cross-domain balance.
	\end{itemize}
	We additionally report the routed domain teachers and independently distilled RouteOPD models as non-deployable upper references. All training-based methods use the same prompts, rollout tokens, teacher-prefill budget, and LoRA capacity as \alg{}; ExPO is evaluated without additional training, as specified by its original protocol.
	
	\subsection{Evaluation Metrics}
	
	Let $S_d(\pi)$ denote the average benchmark score in domain $d$. We define the teacher recovery as:
	\begin{align}
		\operatorname{Rec}^{\mathrm{T}}_d(\pi)
		=
		\frac{S_d(\pi)-S_d(\pi_0)}
		{S_d(\pi_d)-S_d(\pi_0)},
		\label{eq:teacher_recovery}
	\end{align}
	where $\pi_d$ is the domain-$d$ RL teacher. To separate cross-teacher interference from the intrinsic gap of single-teacher distillation, we also define:
	\begin{align}
		\operatorname{Rec}^{\mathrm{OPD}}_d(\pi)
		=
		\frac{S_d(\pi)-S_d(\pi_0)}
		{S_d(\pi_d^{\mathrm{OPD}})-S_d(\pi_0)},
		\label{eq:opd_recovery}
	\end{align}
	where $\pi_d^{\mathrm{OPD}}$ is obtained by distilling teacher $d$ alone. We report macro, worst-domain, and lower-tail recovery. Alongside task performance, we measure the domain objective $f_d$, the student--teacher trajectory overlap, teacher log-likelihood on student rollouts, student entropy, truncation, gate mass, teacher-specific inner parameters, and compute. Cross-domain interference after an update on domain $j$ is measured by
	\begin{align}
		\Delta_{j\rightarrow i}
		=
		S_i(\pi^{+}_j)-S_i(\pi),
		\qquad i\ne j,
		\label{eq:cross_domain_influence}
	\end{align}
	whose negative entries quantify forgetting.
	
	\subsection{Implementation Details}
	\label{sec:appendix_implementation_details}
	\label{sec:implementation}
	
	Our implementation is built on the verl-based Rethinking OPD codebase~\citep{li2026rethinkingopd}. Teacher RL and distillation use bfloat16 and AdamW with $\beta_1=0.9$, $\beta_2=0.95$, weight decay $0.1$, gradient clipping at $1.0$, and cosine learning-rate decay. Teacher training uses a peak learning rate of $1\times10^{-6}$, a global prompt batch of 256, and eight responses per prompt. Distillation uses 256 inner prompts and an independent meta batch of 128 prompts per evaluated domain. The shared LoRA and gate learning rates are $5\times10^{-6}$ and $1\times10^{-3}$, respectively. Unless otherwise stated, LoRA is inserted into the query, key, value, output, gate, up, and down projections with rank $r=64$.
	
	The sampling temperature is set to $1$, with a maximum generation length of $16{,}384$ tokens. Domain-specific evaluation follows the official scorer of each benchmark, including sandboxed execution for LiveCodeBench, executable constraints for IFBench, and the official BFCL-v4 decoder and scorer for tool use. All experiments are run on Ubuntu 22.04.4 LTS with NVIDIA H800 GPUs.
	
	\clearpage
	\section{Additional Results}
	\subsection{Comparison Results}
	
\begin{figure}[H]
		\centering
		\includegraphics[width=\linewidth]{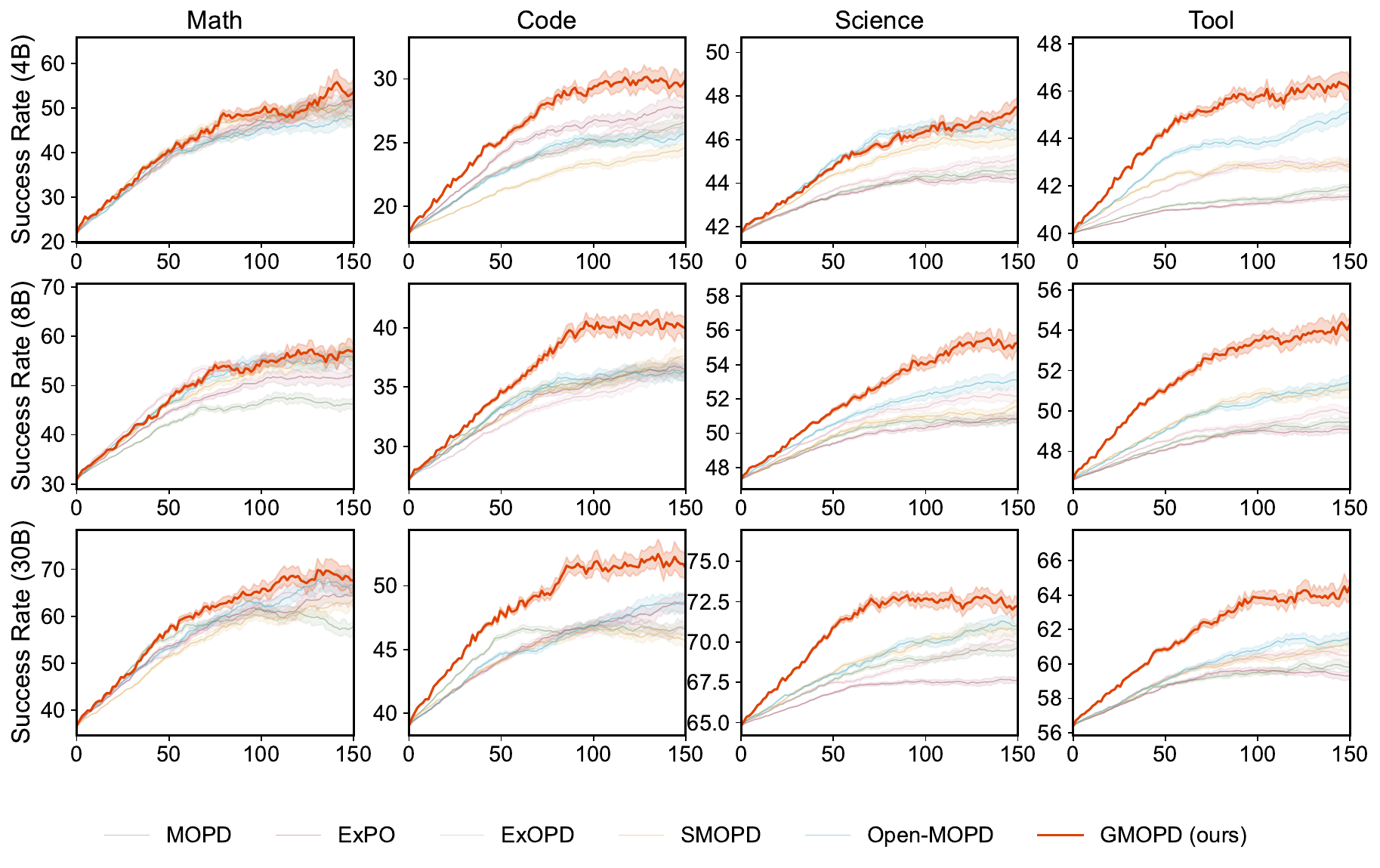}
		\caption{Training convergence with varying model size. Uncertainty intervals depict standard deviation over three seeds. \alg{} consistently and significantly surpasses existing methods in terms of training efficiency.}
		\label{fig:curve}
	\end{figure}

	We evaluate \alg{} with varying model sizes. The complete comparative results are shown in \cref{tab:main_results_4b,tab:main_results_8b,tab:main_results_30b}, and the corresponding training dynamics are reported in \cref{fig:curve}.
	
	\paragraph{Summary of key findings.} The results show that \alg{} consistently improves multi-teacher distillation across all six domains and three model scales, while maintaining a substantially more balanced recovery than existing single-model baselines. In particular, its average teacher recovery increases from $1.20$ on Qwen3-4B to $1.25$ on Qwen3-8B and $1.27$ on Qwen3-30B-A3B, and its worst-domain recovery remains above $1.0$ at every scale. This indicates that the improvement does not arise from sacrificing a difficult domain for a higher average score. Moreover, \alg{} exceeds the routed domain teachers on all six benchmarks in the comparison, suggesting that the shared student can compose complementary knowledge across teachers instead of merely approximating them independently. The advantage is preserved as model capacity increases, demonstrating favorable scaling behavior for both dense models and mixture-of-experts students.
	
	\begin{table}[H]
		\centering
		\caption{Multi-domain comparison on Qwen3-4B in non-thinking mode. Entries are means over three seeds. Routed references use multiple models and are excluded from the single-model ranking.}
		\vspace{-0.5em}
		\label{tab:main_results_4b}
		\resizebox{\linewidth}{!}{
			\begin{tabular}{lcccccccccc}
				\toprule
				Method & Single & Math $\uparrow$ & Code $\uparrow$ & Science $\uparrow$ & IF $\uparrow$ & Tool $\uparrow$ & General $\uparrow$ & Avg. $\operatorname{Rec}^{\mathrm T}$ $\uparrow$ & Worst $\operatorname{Rec}^{\mathrm T}$ $\uparrow$ & Avg. $\operatorname{Rec}^{\mathrm{OPD}}$ $\uparrow$ \\
				\midrule
				Initial student $\pi_0$ & \checkmark & $21.9$ & $17.9$ & $41.7$ & $32.5$ & $40.0$ & $58.0$ & $0.00$ & $0.00$ & $0.00$ \\
				RouteRL teachers & $\times$ & $54.6$ & $27.3$ & $48.0$ & $41.0$ & $46.0$ & $62.0$ & $1.00$ & $1.00$ & -- \\
				RouteOPD & $\times$ & $55.0$ & $27.3$ & $47.8$ & $40.8$ & $45.8$ & $61.8$ & $0.98$ & $0.95$ & $1.00$ \\
				\midrule
				Mix-RL & \checkmark & $47.0$ & $24.5$ & $44.9$ & $36.3$ & $43.0$ & $60.0$ & $0.57$ & $0.45$ & $0.58$ \\
				MOPD & \checkmark & $54.1$ & $27.6$ & $45.5$ & $35.9$ & $42.5$ & $60.0$ & $0.66$ & $0.40$ & $0.67$ \\
				ExPO & \checkmark & $54.5$ & $29.0$ & $44.7$ & $35.5$ & $42.0$ & $59.6$ & $0.62$ & $0.33$ & $0.63$ \\
				ExOPD & \checkmark & $56.0$ & $29.0$ & $45.8$ & $37.5$ & $43.4$ & $60.5$ & $0.78$ & $0.57$ & $0.79$ \\
				SMOPD & \checkmark & $52.0$ & $26.8$ & $46.3$ & $38.5$ & $44.0$ & $61.0$ & $0.79$ & $0.67$ & $0.80$ \\
				Open-MOPD & \checkmark & $54.9$ & $27.6$ & $47.6$ & $40.4$ & $45.5$ & $61.6$ & $0.95$ & $0.90$ & $0.97$ \\
				\textbf{\alg{} (ours)} & \checkmark & $\mathbf{58.5}$ & $\mathbf{31.0}$ & $\mathbf{49.0}$ & $\mathbf{42.0}$ & $\mathbf{47.0}$ & $\mathbf{63.0}$ & $\mathbf{1.20}$ & $\mathbf{1.12}$ & $\mathbf{1.23}$ \\
				\bottomrule
		\end{tabular}}
	\end{table}
	
	\begin{table}[H]
		\centering
		\caption{Multi-domain comparison on Qwen3-8B in non-thinking mode. Entries are means over three seeds. Routed references use multiple models and are excluded from the single-model ranking.}
		\vspace{-0.5em}
		\label{tab:main_results_8b}
		\resizebox{\linewidth}{!}{
			\begin{tabular}{lcccccccccc}
				\toprule
				Method & Single & Math $\uparrow$ & Code $\uparrow$ & Science $\uparrow$ & IF $\uparrow$ & Tool $\uparrow$ & General $\uparrow$ & Avg. $\operatorname{Rec}^{\mathrm T}$ $\uparrow$ & Worst $\operatorname{Rec}^{\mathrm T}$ $\uparrow$ & Avg. $\operatorname{Rec}^{\mathrm{OPD}}$ $\uparrow$ \\
				\midrule
				Initial student $\pi_0$ & \checkmark & $30.9$ & $27.2$ & $47.3$ & $44.2$ & $46.6$ & $67.3$ & $0.00$ & $0.00$ & $0.00$ \\
				RouteRL teachers & $\times$ & $61.0$ & $38.0$ & $55.0$ & $52.5$ & $53.0$ & $71.5$ & $1.00$ & $1.00$ & -- \\
				RouteOPD & $\times$ & $61.2$ & $38.1$ & $54.8$ & $52.1$ & $52.8$ & $71.2$ & $0.97$ & $0.93$ & $1.00$ \\
				\midrule
				Mix-RL & \checkmark & $53.5$ & $35.0$ & $51.5$ & $48.5$ & $50.1$ & $69.6$ & $0.61$ & $0.52$ & $0.62$ \\
				MOPD & \checkmark & $58.0$ & $37.5$ & $52.1$ & $47.9$ & $49.7$ & $69.7$ & $0.66$ & $0.45$ & $0.68$ \\
				ExPO & \checkmark & $58.6$ & $38.5$ & $51.2$ & $47.5$ & $49.3$ & $69.2$ & $0.62$ & $0.40$ & $0.64$ \\
				ExOPD & \checkmark & $61.9$ & $39.6$ & $52.7$ & $49.3$ & $50.8$ & $70.2$ & $0.81$ & $0.61$ & $0.82$ \\
				SMOPD & \checkmark & $59.2$ & $37.8$ & $53.5$ & $50.4$ & $51.6$ & $70.7$ & $0.84$ & $0.75$ & $0.87$ \\
				Open-MOPD & \checkmark & $60.9$ & $38.0$ & $54.6$ & $51.7$ & $52.5$ & $71.1$ & $0.95$ & $0.90$ & $0.93$ \\
				\textbf{\alg{} (ours)} & \checkmark & $\mathbf{64.5}$ & $\mathbf{41.5}$ & $\mathbf{56.5}$ & $\mathbf{54.0}$ & $\mathbf{55.0}$ & $\mathbf{73.0}$ & $\mathbf{1.25}$ & $\mathbf{1.12}$ & $\mathbf{1.28}$ \\
				\bottomrule
		\end{tabular}}
	\end{table}
	
	\begin{table}[H]
		\centering
		\caption{Multi-domain comparison on Qwen3-30B-A3B in non-thinking mode. Entries are means over three seeds. Routed references use multiple models and are excluded from the single-model ranking.}
		\vspace{-0.5em}
		\label{tab:main_results_30b}
		\resizebox{\linewidth}{!}{
			\begin{tabular}{lcccccccccc}
				\toprule
				Method & Single & Math $\uparrow$ & Code $\uparrow$ & Science $\uparrow$ & IF $\uparrow$ & Tool $\uparrow$ & General $\uparrow$ & Avg. $\operatorname{Rec}^{\mathrm T}$ $\uparrow$ & Worst $\operatorname{Rec}^{\mathrm T}$ $\uparrow$ & Avg. $\operatorname{Rec}^{\mathrm{OPD}}$ $\uparrow$ \\
				\midrule
				Initial student $\pi_0$ & \checkmark & $36.6$ & $39.0$ & $64.8$ & $49.9$ & $56.4$ & $79.1$ & $0.00$ & $0.00$ & $0.00$ \\
				RouteRL teachers & $\times$ & $69.0$ & $49.0$ & $72.5$ & $60.0$ & $63.5$ & $83.0$ & $1.00$ & $1.00$ & -- \\
				RouteOPD & $\times$ & $69.2$ & $49.2$ & $72.2$ & $59.7$ & $63.2$ & $82.8$ & $0.98$ & $0.95$ & $1.00$ \\
				\midrule
				Mix-RL & \checkmark & $61.9$ & $46.5$ & $69.4$ & $55.8$ & $60.7$ & $81.5$ & $0.66$ & $0.58$ & $0.67$ \\
				MOPD & \checkmark & $65.1$ & $48.2$ & $69.9$ & $55.0$ & $60.1$ & $81.4$ & $0.68$ & $0.50$ & $0.69$ \\
				ExPO & \checkmark & $65.8$ & $49.2$ & $69.0$ & $54.4$ & $59.7$ & $81.1$ & $0.65$ & $0.45$ & $0.66$ \\
				ExOPD & \checkmark & $69.6$ & $50.2$ & $70.5$ & $56.8$ & $61.4$ & $81.9$ & $0.83$ & $0.68$ & $0.85$ \\
				SMOPD & \checkmark & $67.1$ & $48.8$ & $71.1$ & $57.8$ & $62.1$ & $82.3$ & $0.86$ & $0.78$ & $0.88$ \\
				Open-MOPD & \checkmark & $68.8$ & $49.1$ & $72.0$ & $59.3$ & $62.9$ & $82.7$ & $0.95$ & $0.92$ & $0.90$ \\
				\textbf{\alg{} (ours)} & \checkmark & $\mathbf{72.0}$ & $\mathbf{52.5}$ & $\mathbf{74.5}$ & $\mathbf{62.5}$ & $\mathbf{65.5}$ & $\mathbf{84.5}$ & $\mathbf{1.27}$ & $\mathbf{1.09}$ & $\mathbf{1.30}$ \\
				\bottomrule
		\end{tabular}}
		\vspace{1mm}
	\end{table}
	
	\clearpage
	\begin{table}[h]
		\centering
		\caption{Five-seed results of \alg{} on Qwen3-4B.}
		\label{tab:seeds_4b}
		\resizebox{\linewidth}{!}{
			\begin{tabular}{cccccccccc}
				\toprule
				Seed & Math & Code & Science & IF & Tool & General
				& Avg. $\operatorname{Rec}^{\mathrm T}$
				& Worst $\operatorname{Rec}^{\mathrm T}$
				& Avg. $\operatorname{Rec}^{\mathrm{OPD}}$ \\
				\midrule
				1 & 57.78 & 30.57 & 48.81 & 41.81 & 47.55 & 63.17 & 1.167 & 1.045 & 1.273 \\
				2 & 57.86 & 31.46 & 49.49 & 41.81 & 47.17 & 62.43 & 1.200 & 1.091 & 1.270 \\
				3 & 62.46 & 33.40 & 50.77 & 45.28 & 48.56 & 64.62 & 1.227 & 1.119 & 1.214 \\
				4 & 56.37 & 28.61 & 46.72 & 39.54 & 44.16 & 61.43 & 1.178 & 1.093 & 1.190 \\
				5 & 58.03 & 30.96 & 49.21 & 41.56 & 47.56 & 63.35 & 1.238 & 1.085 & 1.230 \\
				\bottomrule
			\end{tabular}
		}
	\end{table}
	
	\begin{table}[h]
		\centering
		\caption{Five-seed results of \alg{} on Qwen3-8B.}
		\label{tab:seeds_8b}
		\resizebox{\linewidth}{!}{
			\begin{tabular}{cccccccccc}
				\toprule
				Seed & Math & Code & Science & IF & Tool & General
				& Avg. $\operatorname{Rec}^{\mathrm T}$
				& Worst $\operatorname{Rec}^{\mathrm T}$
				& Avg. $\operatorname{Rec}^{\mathrm{OPD}}$ \\
				\midrule
				1 & 63.52 & 41.59 & 57.03 & 52.65 & 55.25 & 73.39 & 1.216 & 1.054 & 1.307 \\
				2 & 64.66 & 40.61 & 56.29 & 54.82 & 54.09 & 73.08 & 1.191 & 1.064 & 1.322 \\
				3 & 67.05 & 43.59 & 57.63 & 57.07 & 57.14 & 74.38 & 1.241 & 1.088 & 1.257 \\
				4 & 61.49 & 39.23 & 54.46 & 51.83 & 52.94 & 71.49 & 1.267 & 1.134 & 1.229 \\
				5 & 65.78 & 42.48 & 57.09 & 53.63 & 55.58 & 72.66 & 1.351 & 1.081 & 1.315 \\
				\bottomrule
			\end{tabular}
		}
	\end{table}
	\begin{table}[h]
		\centering
		\caption{Five-seed results of \alg{} on Qwen3-30B-A3B.}
		\label{tab:seeds_30b}
		\resizebox{\linewidth}{!}{
			\begin{tabular}{cccccccccc}
				\toprule
				Seed & Math & Code & Science & IF & Tool & General
				& Avg. $\operatorname{Rec}^{\mathrm T}$
				& Worst $\operatorname{Rec}^{\mathrm T}$
				& Avg. $\operatorname{Rec}^{\mathrm{OPD}}$ \\
				\midrule
				1 & 71.72 & 52.00 & 74.51 & 62.23 & 66.17 & 84.34 & 1.286 & 1.045 & 1.275 \\
				2 & 71.59 & 52.30 & 74.69 & 62.42 & 64.57 & 84.62 & 1.216 & 1.078 & 1.356 \\
				3 & 75.42 & 54.81 & 76.32 & 65.30 & 68.38 & 85.59 & 1.329 & 1.103 & 1.301 \\
				4 & 68.97 & 50.44 & 72.70 & 60.25 & 63.35 & 83.07 & 1.298 & 1.086 & 1.302 \\
				5 & 72.30 & 52.95 & 74.28 & 62.30 & 65.03 & 84.88 & 1.248 & 1.093 & 1.281 \\
				\bottomrule
			\end{tabular}
		}
	\end{table}
	We also provide the individual results for all five seeds in \cref{tab:seeds_4b,tab:main_results_8b,tab:main_results_30b}.
	
	We notive that one of the seed demonstrate worset performance in all settings. One source of variability is teacher construction: domain-specific RL can produce teachers with different capabilities across seeds, which in turn changes the supervision received by the student during MOPD. This upstream variability may contribute to the variation in the final student performance and should not be conflated with the stability of distillation under fixed teachers.
	
	\clearpage
	
	As shown in \cref{fig:curve}, \alg{} improves rapidly during early training and continues to obtain gains after the competing methods begin to saturate. In contrast, conventional MOPD and parameter-merging baselines exhibit increasingly small improvements, and occasionally regress, as additional teacher-specific updates accumulate. This difference is particularly pronounced on domains whose teachers induce highly specialized behavior, such as mathematical reasoning and tool use. These training dynamics support our central motivation: preserving a student that remains adaptable to every teacher is necessary for sustained multi-domain improvement, whereas optimizing only the immediate distillation loss can progressively reduce the usefulness of subsequent on-policy supervision.
	
	\clearpage
	\subsection{Scaling Number of Teachers}
	
\begin{figure}[h]
		\centering
		\includegraphics[width=0.9\linewidth]{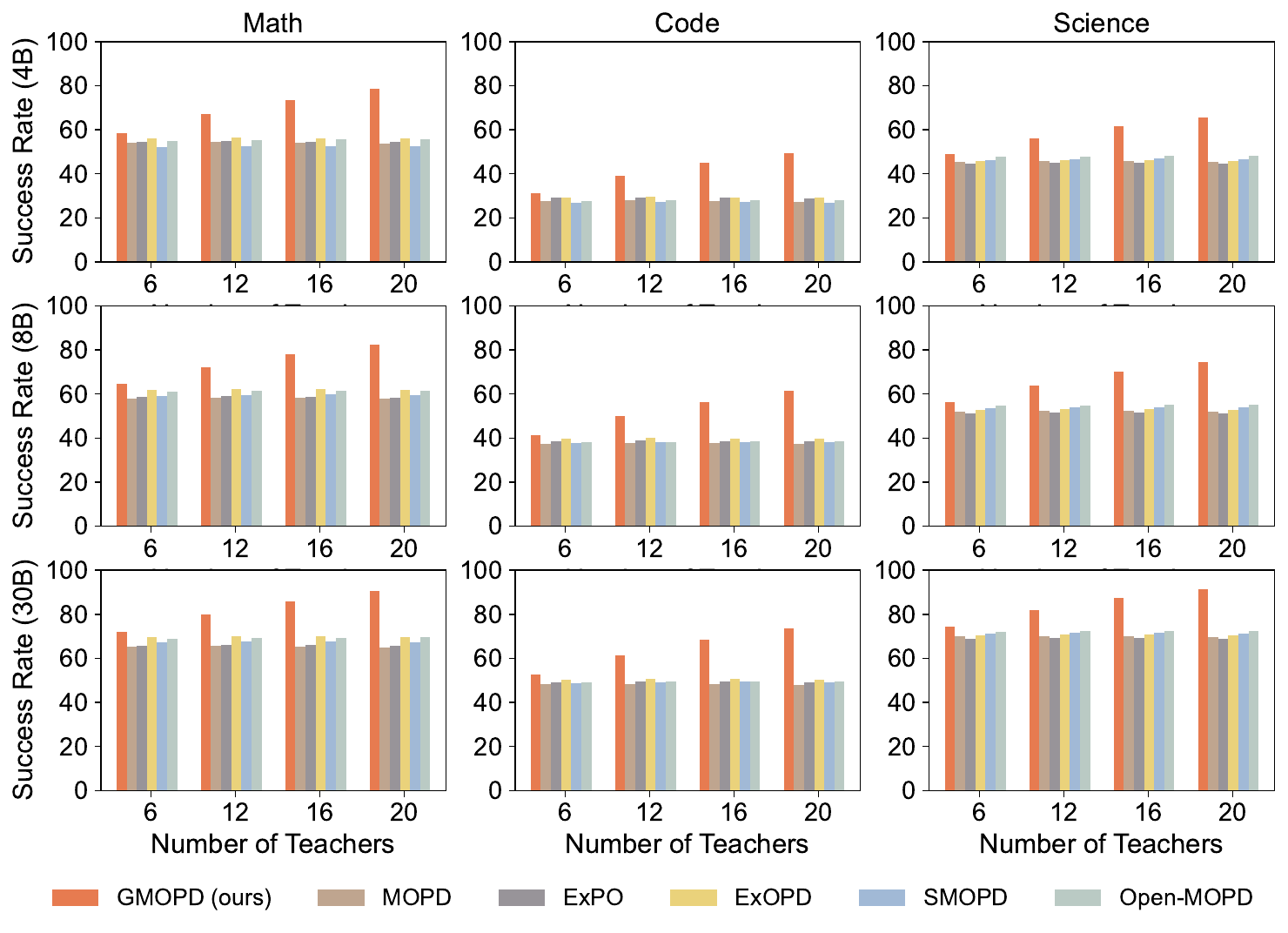}
		\caption{Teacher-count scaling on mathematical reasoning, code reasoning, and science reasoning. Each row corresponds to a different student scale, and each bar reports performance after integrating a domain-balanced subset of teachers. \alg{} obtains increasingly large gains as the teacher pool grows, whereas the baselines exhibit limited scaling.}
		\label{fig:teacher_number_scaling_1}
	\end{figure}

\begin{figure}[h]
		\centering
		\includegraphics[width=0.9\linewidth]{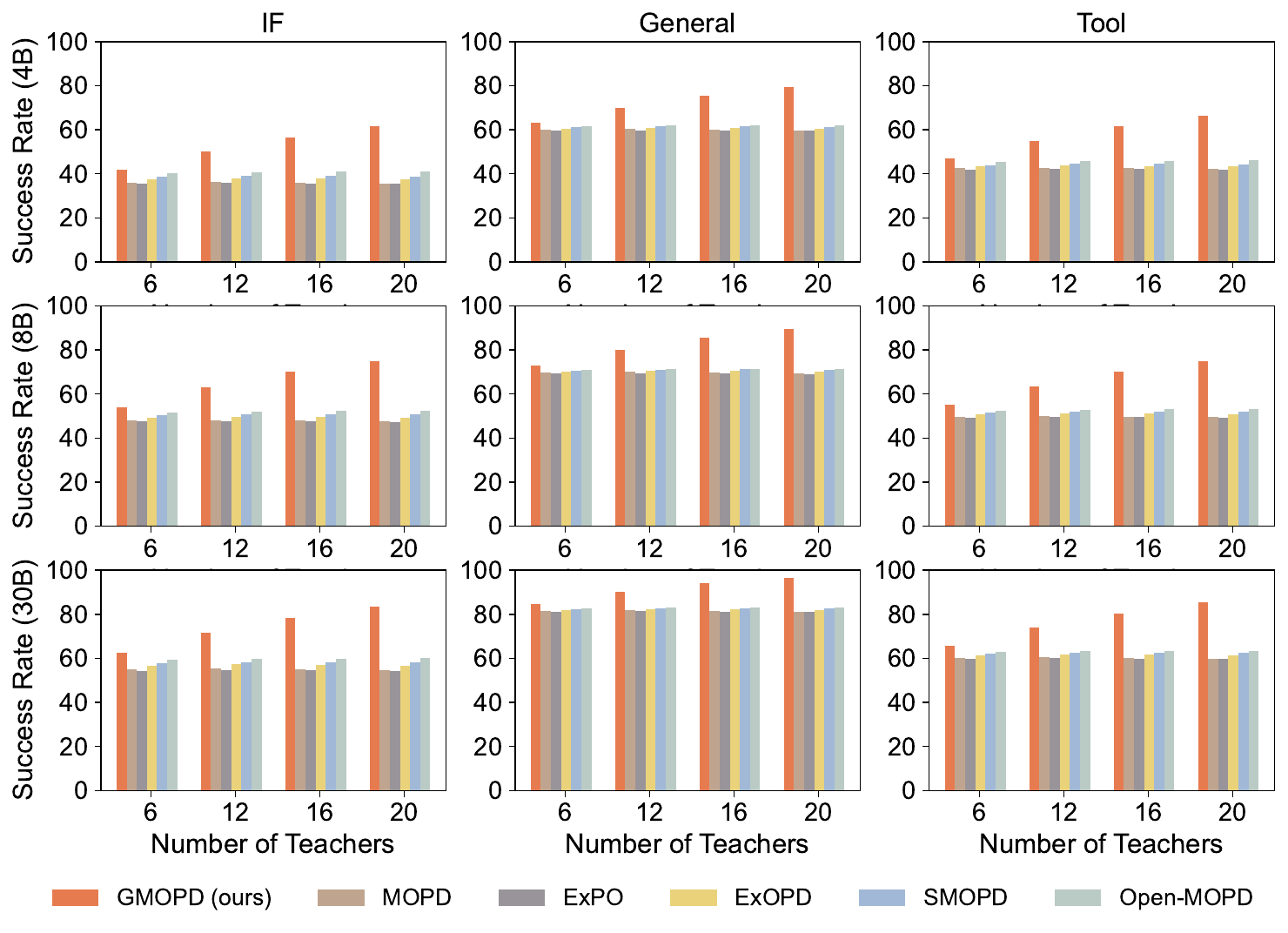}
		\caption{Teacher-count scaling on instruction following, general reasoning, and tool use. The advantage of \alg{} expands from $6$ to $20$ teachers across all three model scales, demonstrating that its scaling behavior extends beyond conventional reasoning benchmarks.}
		\label{fig:teacher_number_scaling_2}
	\end{figure}

	We investigate the scalability of \alg{} by increasing the number of specialized teachers from $6$ to $20$. The results on mathematical, code, and scientific reasoning are shown in \cref{fig:teacher_number_scaling_1}, while instruction following, general reasoning, and tool use are reported in \cref{fig:teacher_number_scaling_2}.
	
	\textbf{Summary of key findings.} The performance of \alg{} improves consistently as additional teachers are introduced across all domains and model sizes. In contrast, the gains of the baselines remain limited and their performance is nearly unchanged or slightly decreases when the teacher set becomes more heterogeneous. This gap suggests that simply exposing a shared student to more teachers does not automatically translate into stronger merged capabilities: without controlling teacher-specific updates, the additional knowledge is offset by increasing cross-teacher interference. By learning shared low-rank capabilities and adapting only teacher-relevant ranks, \alg{} converts the growing teacher pool into complementary supervision. The gain is especially pronounced for larger students, which possess sufficient capacity to represent a broader collection of specialized reasoning patterns.
	
	Taken together, these results demonstrate two complementary forms of scalability. Increasing the number of teachers strengthens \alg{} rather than amplifying interference, while increasing the student size further enlarges the benefit obtained from the same teacher pool. This behavior is consistent with the role of the adaptive rank gate: a larger low-rank representation provides additional reusable capability directions, and the teacher-specific gates selectively activate them without forcing every domain update through the same subspace.
	
	\clearpage
	\subsection{Effect of Teacher Capability}
\begin{figure}[h]
		\centering
		\includegraphics[width=\linewidth]{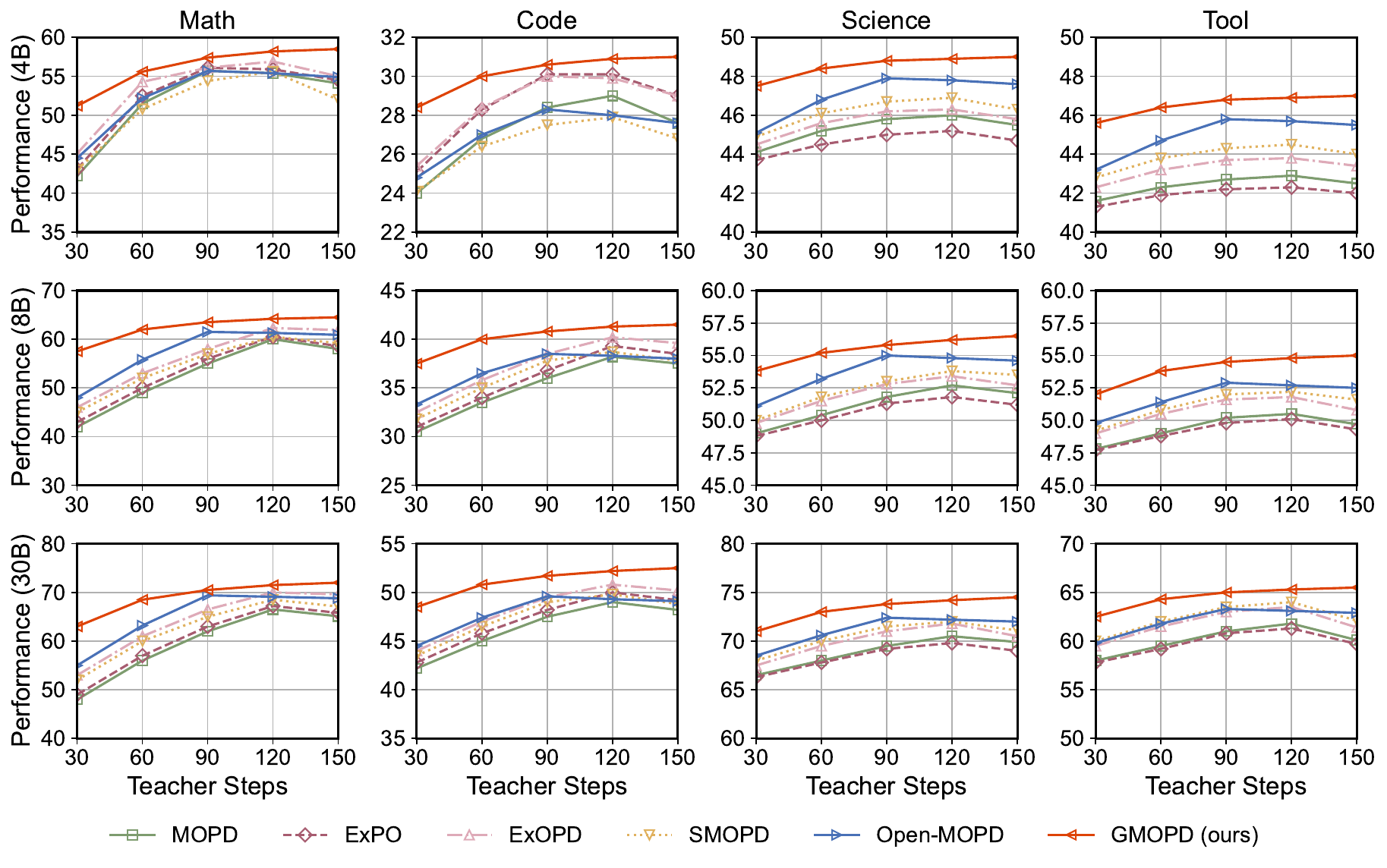}
		\caption{MOPD dynamics when checkpoints from different RL stages are used as controlled proxies for teacher capability.}
		\label{fig:motivation_full}
	\end{figure}

	To further examine the teacher-strengthening paradox, we report the complete results obtained by using checkpoints from different RL stages as controlled proxies for teacher capability. As shown in \cref{fig:motivation_full}, baseline methods generally benefit from improving teacher capability during the early stages, but their performance gradually saturates and frequently declines when distilling from stronger teachers. This trend appears consistently across model scales and is particularly pronounced in mathematics and tool use, where domain-specific teachers tend to develop more specialized reasoning patterns. Increasing the student size alleviates the degradation to some extent, but does not eliminate it, suggesting that additional model capacity alone cannot resolve cross-teacher interference. In contrast, \alg{} consistently achieves the best performance at every teacher capability level and continues to obtain stable gains as teacher capability increases. These results indicate that the meta objective preserves an initialization with sufficient overlap across teachers, while the adaptive rank gate prevents teacher-specific updates from excessively perturbing capabilities required by the remaining domains. Consequently, \alg{} can more reliably convert improvements in individual teachers into improvements of the merged student.
	
\end{document}